\pdfoutput=1
\documentclass[journal]{IEEEtran}

\usepackage{cite}
\usepackage{amsmath}
\usepackage{newtxtext,newtxmath}
\usepackage{graphicx}
\usepackage{xcolor}
\usepackage{xurl}
\usepackage[hidelinks]{hyperref}
\usepackage{booktabs}
\usepackage{array}
\usepackage{multirow}
\usepackage{placeins}
\usepackage{microtype}
\DeclareMathSizes{8}{8}{8}{8}
\newcolumntype{L}[1]{>{\raggedright\arraybackslash}m{#1}}
\newcolumntype{C}[1]{>{\centering\arraybackslash}m{#1}}
\newcolumntype{R}[1]{>{\raggedleft\arraybackslash}m{#1}}
\newcolumntype{M}[1]{>{\raggedright\arraybackslash}m{#1}}
\newcolumntype{V}[1]{>{\centering\arraybackslash}m{#1}}
\newcommand{\theadC}[1]{\begin{tabular}[c]{@{}c@{}}#1\end{tabular}}
\newcommand{\theadL}[1]{\begin{tabular}[c]{@{}l@{}}#1\end{tabular}}
\newcommand{\theadR}[1]{\begin{tabular}[c]{@{}r@{}}#1\end{tabular}}
\newcommand{\fpair}[2]{\makebox[2.80em][r]{#1}\makebox[0.75em][c]{/}\makebox[2.80em][l]{#2}}
\newcommand{\spair}[2]{\makebox[2.25em][r]{#1}\makebox[0.75em][c]{/}\makebox[2.25em][l]{#2}}
\newcommand{\tpair}[3]{\makebox[2.05em][r]{#1}\makebox[0.75em][c]{/}\makebox[2.05em][r]{#2}\makebox[0.75em][c]{/}\makebox[2.05em][r]{#3}}
\newcommand{\apair}[2]{\makebox[2.80em][r]{#1}\makebox[1.15em][c]{$\to$}\makebox[2.80em][l]{#2}}
\newcommand{\msd}[2]{\makebox[2.80em][r]{#1}\makebox[0.95em][c]{$\pm$}\makebox[2.80em][l]{#2}}
\newcommand{\mval}[1]{\makebox[2.80em][r]{#1}\phantom{\makebox[0.95em][c]{$\pm$}\makebox[2.80em][l]{0.0000}}}

\begin{document}
\bstctlcite{IEEEexample:BSTcontrol}

\markboth{}{}

\title{Maps as Claims: OpenMapTrust for Verifying Open Vector Maps Against Earth Observation Evidence}

\author{%
	Yuzhe~Sun,
	Zhe~Dong,
	Haochen~Jiang,
	Yuchen~Ma,
	Tianzhu~Liu,~\IEEEmembership{Member,~IEEE},
	and~Yanfeng~Gu,~\IEEEmembership{Senior~Member,~IEEE}%
	\thanks{This work was supported by the National Natural Science Foundation of China under Grant 626B2074. \emph{(Corresponding author: Yanfeng~Gu.)}}%
	\thanks{Y. Sun, Z. Dong, H. Jiang, Y. Ma, T. Liu, and Y. Gu are with the School of Electronics and Information Engineering, Harbin Institute of Technology, 92 West Dazhi Street, Nangang District, Harbin 150001, China (e-mail: guyf@hit.edu.cn).}%
}

\maketitle

\begin{abstract}
Disaster response, urban planning, climate risk modeling, and geospatial
artificial intelligence depend on structured vector maps alongside Earth
observation imagery. Because authoritative municipal cadastres are costly and
unevenly maintained worldwide, open vector maps exemplified by OpenStreetMap
have become primary spatial infrastructure for both field operations and
foundation-model training. Yet collaboratively maintained maps offer no
object-level guarantees of completeness, geometric alignment, or currency, and
treating raw community vectors as clean ground truth distorts both
representation learning and downstream decisions. Here we introduce
OpenMapTrust, a benchmark and evaluation framework that reformulates open-map
quality assessment as object-level verification of geographic claims against
co-registered overhead imagery, decoupling visible physical agreement from
unobservable change timing. Instantiated on OpenStreetMap across 19 regions in
nine countries, OpenMapTrust pairs 49,786 usable human-audited claims across
2,576 scenes covering buildings, candidate omissions, road segments, and road
junctions with national aerial surveys and sub-decimeter drone orthophotos,
recording observational verdicts, 30 physical failure causes, annotator
certainty, and review effort. Benchmarking 13 frozen foundation models across
five remote-sensing paradigms with a parameter-free spatial probe over each
object and its 12-meter neighborhood reveals a pronounced cross-domain
reversal. Fine-stride aerial reconstruction and dense map supervision lead on
matched national aerial imagery, whereas open-world multi-scale
self-distillation generalizes best to international aerial and drone surveys,
and vision--language alignment maintains the most reliable cross-domain
probability calibration. Guided by calibrated uncertainty, selective
verification exceeds 91\% in-domain and 84\% zero-shot accuracy on decidable
claims at half coverage while accelerating human defect discovery nearly
fivefold in-domain and threefold across unseen countries. The project page and
interactive verification demo are available at
\url{https://hityzsun.github.io/OpenMapTrust/}.
\end{abstract}


\section{Introduction}
\label{sec:introduction}

\begin{figure*}[t]
\centering
\includegraphics[width=\textwidth]{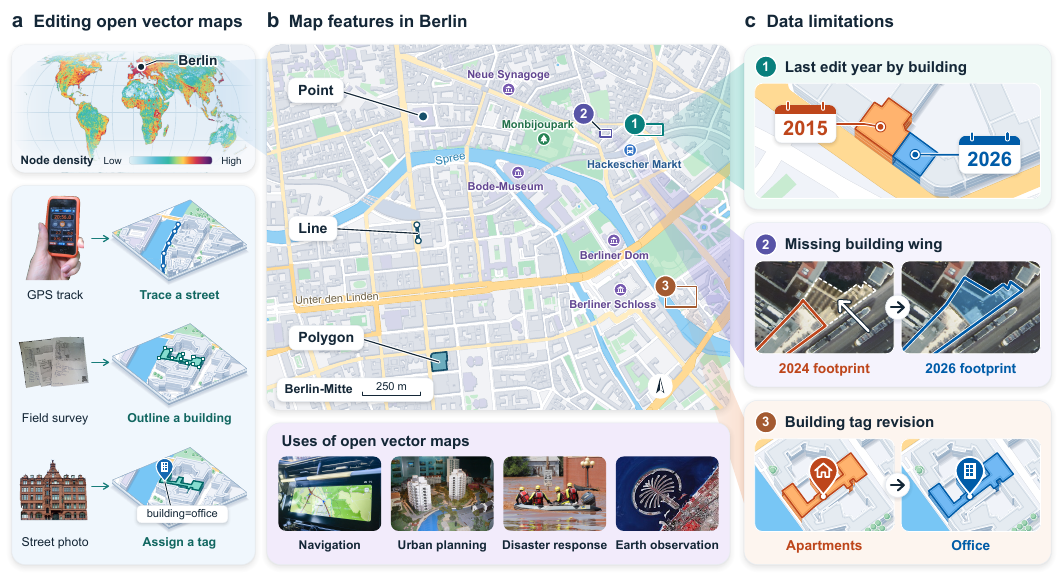}
\caption{Collaborative mapping workflows, vector primitives, downstream
applications, and empirical data-quality challenges in open vector maps,
illustrated with OpenStreetMap (OSM) in Berlin. (a)~Global relative node
density and volunteer editing workflows for tracing streets, outlining
buildings, and assigning semantic attributes. (b)~Point, line, and polygon
primitives in Berlin-Mitte supporting navigation, urban planning, disaster
response, and Earth observation analysis. (c)~Three empirical quality
limitations documented across historical Berlin snapshots: asynchronous
building update years, a newly constructed wing omitted from earlier
footprints, and delayed functional tag revisions.}
\label{fig:concept}
\end{figure*}

Satellites, national aerial surveys, and community uncrewed aerial vehicles
(UAVs) now collect petabytes of optical imagery each year. Coupled with advances
in deep representation learning~\cite{zhu2017dlrs}, this observational stream
has shifted remote sensing from standalone scene recognition toward operational
humanitarian, urban, and sustainability decision
support~\cite{persello2022sdg,tuia2024ai4eo}. In disaster routing, urban
planning, climate risk assessment, navigation, and geospatial artificial
intelligence, downstream systems rarely act on raw pixels alone. Instead, they
rely on structured vector maps to answer concrete spatial questions: which
buildings lie inside a flood zone, whether a road corridor connects at grade, or
where informal settlements have expanded. Authoritative municipal cadastres and
commercial map databases, however, remain expensive to maintain, fragmented
across jurisdictions, and frequently unavailable in fast-growing regions. Owing
to its global reach, open license, and continuous community curation,
OpenStreetMap (OSM) and derivative ecosystems such as Overture Maps have
emerged as the flagship realization of volunteered geographic
information~\cite{goodchild2007vgi}, providing rich point, line, and polygon
primitives worldwide, as illustrated in
Fig.~\ref{fig:concept}(a)--(b)~\cite{osmElements,haklay2010}. Beyond serving
field operations where official surveys are absent, open vector maps now anchor
large-scale vector supervision across remote-sensing machine learning and
geospatial foundation models~\cite{vargasmunoz2021osm}.

Despite this broad adoption, collaboratively edited maps are not error-free
reference truth. Early comparisons against national survey baselines exposed
marked positional offsets and contributor-density gradients across districts and
street corridors~\cite{girres2010,neis2012street}, while intrinsic edit-history
frameworks and studies of corporate mapping campaigns demonstrated that
structural completeness, geometric alignment, and semantic tag currency evolve
asynchronously even within mature cities, as shown in
Fig.~\ref{fig:concept}(c)~\cite{barron2014,anderson2019corporate}. At global
scale, although user-generated road networks now exceed 80\% completeness across
much of the world~\cite{barringtonleigh2017roads}, urban building footprints and
functional attributes remain heavily skewed toward Europe and North America
relative to rapidly urbanizing regions across Latin America, Africa, and
Asia~\cite{herfort2023completeness,biljecki2023quality}. This uneven fidelity
creates two coupled vulnerabilities for geospatial AI. Upstream, whereas early
aerial road detectors explicitly modeled incomplete map vectors as noisy
labels~\cite{mnih2010roads}, modern continental building
catalogs~\cite{sirko2021openbuildings} and foundation-model pretraining
corpora~\cite{bastani2023satlas,jakubik2023prithvi} routinely rasterize raw
community vectors as clean binary ground truth~\cite{roscher2024datacentric}:
unmapped structures penalize accurate detectors as false alarms, demolished
footprints reward hallucinated roofs, and regional mapping gaps become encoded
directly into model weights. Downstream, automated mapping pipelines that
cannot separate genuine map defects from tree canopy occlusion or image
misregistration risk propagating false geometry into operational
decisions~\cite{ghamisi2025responsible}.

Existing remote-sensing benchmarks do not measure this verification challenge.
Cross-city semantic extraction datasets~\cite{maggiori2017inria,vanetten2018spacenet,xia2023openearthmap}
and standardized foundation-model evaluation suites such as
GEO-Bench~\cite{lacoste2023geobench}, EarthNets~\cite{xiong2024earthnets}, and
PANGAEA~\cite{marsocci2024pangaea} pose inference in a single direction: given
an image, predict a raster mask or scene label assumed to be correct. Whenever
a vector map and an overhead image disagree in practice, one-way extraction
breaks down. A mapped building polygon in Chicago may sit over a cleared
circular tank pad that an aerial model misclassifies as a shifted building with 0.77
confidence, while a 0.10~m/pixel drone mosaic in Medell\'in can combine
unmapped hillside roofs with scene-wide datum drift, as examined in
Section~\ref{sec:results}. Current benchmarks provide neither an object-level
verification score tied to persistent map identifiers nor a principled
abstention state when foliage, shadow, or blur obscures the ground.

To address this gap, we formulate open-map quality assessment as object-level
verification against co-registered EO evidence in Section~\ref{sec:benchmark}.
OpenMapTrust treats each existing map element or candidate omission proposal as
a verifiable \emph{geographic claim}, pairs it with overhead imagery, and
predicts an auditable \emph{observational verdict} indicating whether visual
evidence supports the claim, contradicts it, exposes a geometric or topological
misalignment, or lacks sufficient clarity for a reliable decision. Separating
visible physical agreement from unobservable construction or demolition dates
keeps human annotations objective and reproducible even when public orthophotos
lack exact acquisition timestamps.

Across 19 study regions in nine countries, OpenMapTrust collects 50,000
human-audited claims, yielding 49,786 usable instances across 2,576
non-overlapping scenes. Using a parameter-free spatial linear probe over each
object footprint, its 12-meter surrounding neighborhood ring, and scene context
in Section~\ref{sec:protocol}, we evaluate 13 frozen foundation models spanning
five remote-sensing paradigms alongside image-blind and scene-only controls.
Our investigation centers on four research questions:
\begin{itemize}
\item \textbf{RQ1: Architecture, supervision, and scale transfer.}
\emph{Why do leading encoders reverse rank between 1.25~m national aerial
surveys and 0.10--0.50~m international imagery?} Verification performance
tracks spatial output stride, supervision objective, and pretraining scale
diversity. Dense map supervision and patch-8 aerial reconstruction lead on
1.25~m U.S.\ tiles, whereas open-world multi-scale self-distillation transfers
best across sensors and resolutions, outperforming fixed-scale satellite twins
on sub-decimeter drone mosaics.
\item \textbf{RQ2: Nonvisual shortcuts and neighborhood context.}
\emph{Can nonvisual metadata mimic visual verification in-domain, and is
pooling strictly inside a polygon sufficient?} Candidate-miner metadata reach
0.4197 Macro-F1 in-domain without inspecting pixels before collapsing to 0.2820
abroad. Visually, expanding interior pooling with a 12-meter surrounding ring
and scene context raises U.S.\ Macro-F1 from 0.4273 to 0.4809 by capturing roof
eaves, wall shadows, and connecting road approaches while insulating probes
against input normalization shifts.
\begin{table*}[t]
\caption{Comparison of representative paradigms in open-map analysis and Earth observation foundation-model benchmarking.}
\label{tab:map-treatments}
\centering
\footnotesize\microtypesetup{protrusion=false}
\setlength{\tabcolsep}{2.3pt}
\renewcommand{\arraystretch}{1.18}
\begin{tabular*}{\textwidth}{@{\extracolsep{\fill}}L{0.372\textwidth}L{0.288\textwidth}C{32pt}C{36pt}C{38pt}C{41pt}@{}}
\toprule
\textbf{Paradigm and Representative Works} & \textbf{Primary Inference Unit} & \theadC{\textbf{EO as}\\\textbf{Evidence}} & \theadC{\textbf{Object ID}\\\textbf{Retained}} & \theadC{\textbf{Explicit}\\\textbf{Abstention}} & \theadC{\textbf{Calibration}\\\textbf{\& Triage}} \\
\midrule
Semantic and instance extraction~\cite{maggiori2017inria,vanetten2018spacenet,xia2023openearthmap,bastani2023satlas}
& Pixel mask (map treated as truth) & $\times$ & $\times$ & $\times$ & $\times$ \\
Intrinsic community quality analytics~\cite{neis2012street,barron2014,barringtonleigh2017roads,herfort2023completeness}
& District or contributor edit history & $\times$ & $\times$ & -- & $\times$ \\
Authoritative cadastral comparison~\cite{haklay2010,girres2010,fan2014munich}
& Vector object in surveyed cities & $\times$ & $\checkmark$ & $\times$ & $\times$ \\
Change detection and graph extraction~\cite{daudt2018fcsiam,zheng2021changestar,bastani2018roadtracer,he2020sat2graph,hetang2024samroad}
& Pixel difference or de novo graph & $\checkmark$ & $\times$ & $\times$ & $\times$ \\
EO foundation-model benchmarks~\cite{lacoste2023geobench,xiong2024earthnets,marsocci2024pangaea,sumbul2021bigearthnetmm,li2025reobench,yuan2026chatearthbench}
& Scene class, mask, or caption & $\checkmark$ & $\times$ & $\times$ & $\times$ \\
\textbf{OpenMapTrust (this work)}
& \textbf{Identifiable vector claim and scene roll-up} & $\checkmark$ & $\checkmark$ & $\checkmark$ & $\checkmark$ \\
\bottomrule
\end{tabular*}
\end{table*}

\item \textbf{RQ3: Physical failure attribution and shared structural limits.}
\emph{Can frozen encoders identify why a claim fails, and where do single-object
probes break down?} Frozen spatial features separate seven physical failure
mechanisms up to 0.4041 Macro-F1 in-domain and 0.3905 abroad, with dense
supervised and open-world self-distilled models preserving physical cause
grounding far better than masked EO encoders. Evaluating one polygon in
isolation, however, leaves every encoder unable to distinguish scene-wide
registration drift from missing buildings, misclassifying up to 68\% of
misregistered omissions as unmapped roofs.
\item \textbf{RQ4: Uncertainty calibration and human-in-the-loop auditing.}
\emph{Can frozen verifiers quantify both self-error risk and human visual
hesitation to accelerate map curation?} Vision--language alignment achieves the
lowest cross-domain calibration error at 0.0504 to 0.0581, open-world
self-distillation best flags its own cross-domain mistakes at 0.6739 AUROC, and
linear certainty heads expose latent visual ambiguity inside supervised
encoders up to 0.6827 AUROC. In selective auditing, calibrated verifiers reach
91.4\% in-domain and 84.0\% zero-shot accuracy on decidable claims at 50\%
coverage and concentrate 4.71 times and 2.93 times more actionable defects than
random inspection within a 10\% review budget.
\end{itemize}

Section~\ref{sec:paradigms} reviews existing open-map analysis paradigms and
remote-sensing foundation-model lineages. Section~\ref{sec:benchmark} details
the OpenMapTrust verification protocol, multi-sensor curation, and empirical
discrepancy patterns. Section~\ref{sec:protocol} specifies the 13-model zoo,
parameter-free spatial linear probe, and evaluation metrics.
Section~\ref{sec:results} presents cross-domain, diagnostic, qualitative, and
human-in-the-loop experiments, and Section~\ref{sec:perspectives} distills
model selection guidelines, upstream label filtering strategies, and
architectural priorities for next-generation geospatial foundation models.

\section{Paradigms in Open-Map Analysis and Geospatial Foundation Models}
\label{sec:paradigms}

\subsection{How Remote Sensing Treats Open Vector Maps Today}
\label{subsec:map-paradigms}

Research linking remote-sensing imagery with crowd-maintained vector maps has
progressed along four principal directions alongside standardized foundation-model
benchmark suites, as summarized in Table~\ref{tab:map-treatments}.

\textbf{Open maps as assumed ground truth.} Pixel-wise semantic benchmarks~\cite{maggiori2017inria,vanetten2018spacenet,xia2023openearthmap},
polygonal building extractors based on frame fields or vertex
graphs~\cite{girard2021framefield,zorzi2022polyworld}, and multi-task aerial
pretraining pipelines~\cite{bastani2023satlas} convert community footprints and
road ways into dense supervision targets scored by intersection-over-union or
average precision. Even when early road learners tolerated incomplete
masks~\cite{mnih2010roads}, evaluation still equated map reproduction with
physical reality: any discrepancy is resolved in favor of the map by
definition, making it impossible to audit map defects or estimate pervasive
label errors entering pretrained weights~\cite{northcutt2021confident,roscher2024datacentric}.

\textbf{Intrinsic community analytics and municipal cadastres.} Geographic
information science has approached open-map quality---most extensively through
OSM---from two non-imagery angles:
intrinsic frameworks that infer reliability from contributor history, street
evolution, and regional completeness or attribute
patterns~\cite{neis2012street,barron2014,barringtonleigh2017roads,herfort2023completeness,biljecki2023quality},
and extrinsic audits that match community vectors against municipal cadastres
and official building footprints~\cite{haklay2010,girres2010,fan2014munich}.
Intrinsic indicators flag under-mapped districts globally without external
data, yet never inspect ground pixels to verify whether an individual building
still stands. Cadastral matching achieves object-level precision but remains
confined to jurisdictions that maintain and release authoritative surveys.

\textbf{Change detection and de novo graph extraction.} Bi-temporal Siamese and
Transformer change detectors~\cite{daudt2018fcsiam,vanetten2021sn7,chen2022bit},
single-temporal object change frameworks~\cite{zheng2021changestar}, and
automated road-graph extractors evolving from iterative tracing and joint
orientation learning~\cite{mattyus2017deeproadmapper,bastani2018roadtracer,batra2019connectivity}
to graph-tensor and foundation-model decoders~\cite{he2020sat2graph,hetang2024samroad}
restore overhead imagery as primary evidence, yet discard persistent database
identity. A raster difference mask or newly traced graph does not specify which
persistent map-feature identifier failed, separate building demolition from
coordinate translation, or distinguish tree canopy occlusion from a missing
road corridor.

\begin{figure*}[t]
\centering
\includegraphics[width=\textwidth]{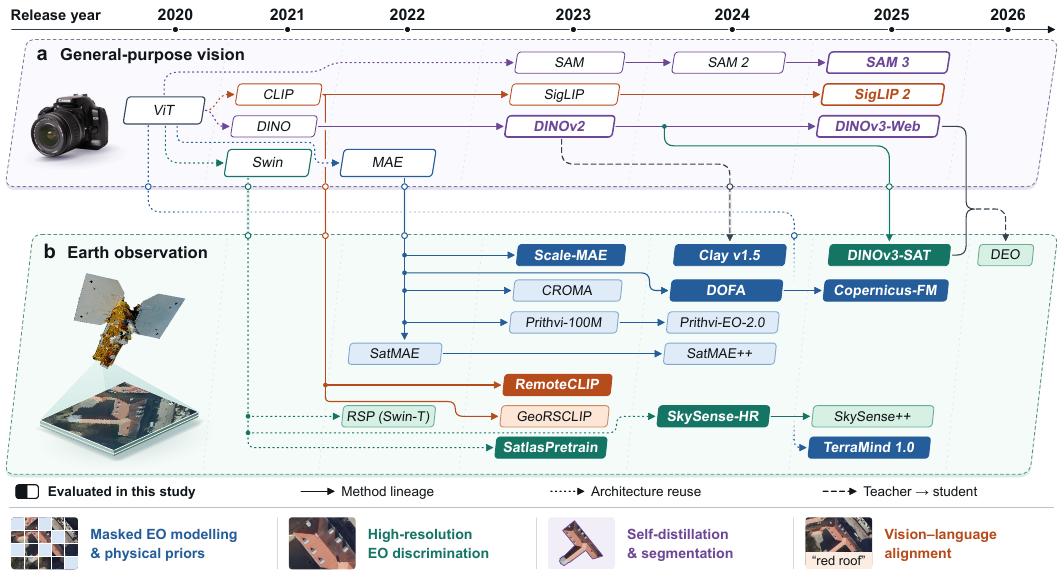}
\caption{Methodological lineage connecting general-purpose vision encoders and
Earth observation foundation models from 2020 to 2026. (a)~General-purpose
vision architectures and open-world pretraining frameworks. (b)~Foundation
models developed or adapted for Earth observation, where bold cards highlight
the 13 frozen backbones evaluated in this study across five operational
paradigms. Arrow styles distinguish methodological succession, architectural
reuse, and teacher--student distillation across masked modeling,
high-resolution discrimination, multi-scale self-distillation, and
vision--language alignment.}
\label{fig:paradigms-mechanisms}
\end{figure*}

\textbf{Geospatial foundation-model benchmarks.} Multi-sensor evaluation suites
including BigEarthNet-MM~\cite{sumbul2021bigearthnetmm},
GEO-Bench~\cite{lacoste2023geobench}, EarthNets~\cite{xiong2024earthnets}, and
PANGAEA~\cite{marsocci2024pangaea}, together with recent robustness and
region-grounded vision--language evaluations in
REOBench~\cite{li2025reobench}, GeoChat~\cite{kuckreja2024geochat}, and
ChatEarthBench~\cite{yuan2026chatearthbench}, have established disciplined
frozen-backbone protocols across sensors, corruptions, and multimodal tasks.
OpenMapTrust extends this frozen-encoder methodology from anonymous pixel grids
to identifiable vector claims, employing automated extractors strictly to
surface candidate locations rather than define reference truth.

\subsection{Five Foundation-Model Paradigms Commonly Used in Remote Sensing}
\label{subsec:fm-taxonomy}

Contemporary vision and geospatial foundation models build predominantly on
patch-based Vision Transformers~\cite{dosovitskiy2021vit} and hierarchical
shifted-window pyramids~\cite{liu2021swin}, trained under self-supervised,
boundary-supervised, or multimodal objectives surveyed across remote
sensing~\cite{wang2022sslreview,xiao2025rsfmsurvey,marsocci2024pangaea}.
To connect verification behavior to concrete architectural causes rather than
treat models as a leaderboard, we organize 13 widely adopted encoders into five
operational paradigms within the 2020--2026 lineage linking general-purpose
vision and Earth observation, shown in Fig.~\ref{fig:paradigms-mechanisms}(a)--(b).
Grouping models by supervision signal and pretraining imagery domain isolates
the distinct contributions of training objective, resolution prior, and spatial
output stride:

\begin{figure*}[t]
\centering
\includegraphics[width=\textwidth]{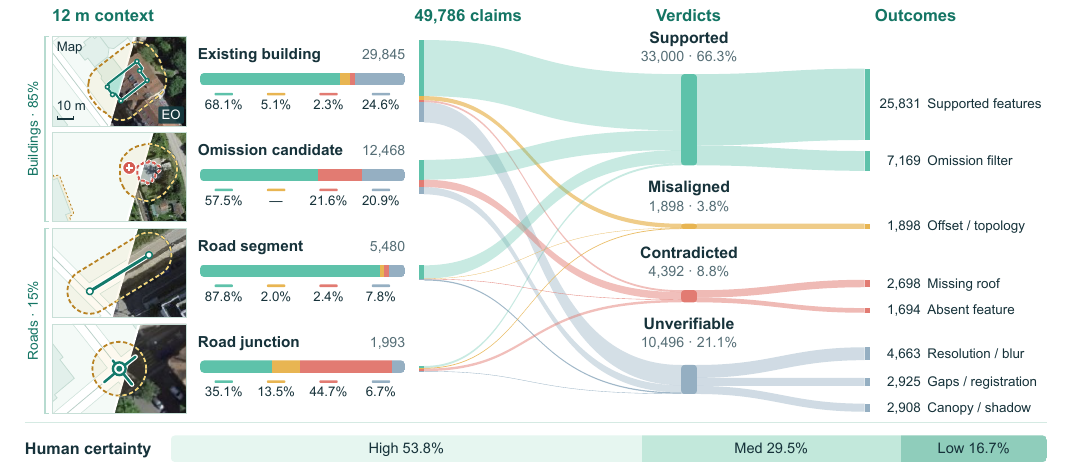}
\caption{Observational verification protocol, claim-queue distributions, and
physical audit outcomes across the 49,786 usable claims in OpenMapTrust. Left
panels show co-registered vector-and-orthophoto split views in Basel for
existing buildings, candidate building omissions outside a four-pixel map
buffer, road segments, and road junctions, each enclosed by its 12-meter
neighborhood ring. Center and right flows map per-queue verdict proportions
into four unified observational states and eight physical outcome categories
derived from 30 failure-reason codes. The bottom bar summarizes three-tier
human annotator certainty across the benchmark.}
\label{fig:taxonomy-reasons}
\end{figure*}

\begin{enumerate}
\item \textbf{G1: Masked and Physics-Conditioned EO Models.}
Adapting masked image autoencoding~\cite{he2022mae} to overhead sensors has
spawned temporal and multi-scale reconstruction in SatMAE, RingMo, and
SatMAE++~\cite{cong2022satmae,sun2023ringmo,noman2024satmaepp}, three-dimensional
spectral-spatial modeling in SpectralGPT and
Prithvi-EO-2.0~\cite{hong2024spectralgpt,szwarcman2024prithvi2}, and joint
radar--optical masked contrast in CROMA~\cite{fuller2023croma}. Across this
family, token projections are conditioned on physical metadata such as ground
sampling distance (GSD), wavelength, or patch ground area. Among the five G1
encoders evaluated here, Clay~v1.5~\cite{clay2024v15} pairs dynamic wavelength
embeddings with a fine patch-8 backbone (ViT-L/8) trained largely on 0.6--1~m
aerial orthophotos alongside Sentinel composites; Scale-MAE~\cite{reed2023scalemae}
introduces GSD-aware positional encodings on 0.3--1~m RGB scenes;
DOFA~\cite{xiong2024dofa} and Copernicus-FM~\cite{wang2025copernicusfm} generate
patch weights via spectral and area hypernetworks over predominantly 10--60~m
orbital archives; and TerraMind~1.0~\cite{jakubik2025terramind} learns masked
correlation across tokenized Sentinel-2 modalities. Contrasting patch-8 Clay
against patch-16 siblings directly isolates spatial stride and orbital versus
aerial pretraining priors.
\item \textbf{G2: Self-Supervised Discriminative EO Models.}
Discriminative EO self-supervision originated with seasonal contrastive learning
in SeCo~\cite{manas2021seco} and empirical overhead backbone pretraining in
RSP~\cite{wang2023rsp}, before scaling to multi-granularity and
semantic-enhanced satellite foundation models in SkySense and
SkySense++~\cite{guo2024skysense,wu2025skysensepp}. By enforcing view
invariance and local-to-global consistency directly on sub-meter orbital
imagery, these encoders capture fine overhead semantics at fixed satellite
viewing geometry. Here, DINOv3-SAT~\cite{simeoni2025dinov3} applies ViT-L/16
self-distillation to 493 million 0.6~m satellite tiles, whereas the
654-million-parameter SkySense-HR~\cite{guo2024skysense} trains
multi-granularity contrastive learning over a Swin-v2-H hierarchy whose public
final stage outputs a 1/32 feature lattice, allowing direct comparison between
1/16 and 1/32 token grids as well as orbital versus drone viewing scales.
\item \textbf{G3: Open-World Multi-Scale Self-Distilled Models.}
Building on label-free teacher--student self-distillation in
DINO~\cite{caron2021dino}, open-world encoders represented by ViT-L/14
DINOv2~\cite{oquab2023dinov2} trained on 142 million curated photographs and
ViT-L/16 DINOv3-Web~\cite{simeoni2025dinov3} trained on 1.69 billion web images
learn dense part-to-whole correspondence across unconstrained camera distances
and viewing angles without sensor metadata. Because DINOv3-Web shares the exact ViT-L/16
architecture and training objective of DINOv3-SAT, comparing the pair cleanly
separates open-world perspective and scale diversity from fixed-altitude
orbital pretraining.

\item \textbf{G4: Dense Map and Boundary Supervised Models.}
Supervised spatial encoders learn explicit object contours from either domain
vector maps or promptable segmentation hierarchies spanning
SAM~\cite{kirillov2023sam} and SAM~2~\cite{ravi2024sam2}. In our evaluation,
SatlasPretrain~\cite{bastani2023satlas} trains a multi-stage Swin-B pyramid
retaining 4-, 8-, and 16-pixel resolutions directly against aerial building
polygons, road centerlines, and intersections, whereas
SAM~3~\cite{carion2025sam3} scales boundary supervision to a
450-million-parameter ViT-32L/14 encoder trained on one billion masks across
1008-pixel windows. Direct contour supervision sharpens sensitivity to small
roofs, coordinate offsets, and narrow junctions, while testing whether
training-domain textures or class-agnostic mask priors induce cross-domain
overconfidence.
\item \textbf{G5: Vision--Language Contrastive Models.}
Rooted in image--text contrastive pretraining in CLIP~\cite{radford2021clip}
and pairwise sigmoid alignment in SigLIP~\cite{zhai2023siglip}, vision--language
encoders map overhead scenes into a shared semantic space either through
domain-curated remote-sensing pairs as in RemoteCLIP and
GeoRSCLIP~\cite{liu2024remoteclip,zhang2024georsclip} or through web-scale
multimodal alignment. We evaluate EO-adapted ViT-L/14
RemoteCLIP~\cite{liu2024remoteclip} alongside generalist ViT-L/16
SigLIP~2~\cite{tschannen2025siglip2}, which augments sigmoid text alignment
with dense local self-distillation and region captioning, testing whether
language grounding stabilizes cross-sensor logits and how much spatial acuity
local distillation recovers.
\end{enumerate}

\begin{table*}[t]
\caption{Specification of the four OpenMapTrust-v1 verification queues, audited usable claim counts ($N=49,786$), verdict distributions, and primary physical failure causes.}
\label{tab:verdict-protocol}
\centering
\footnotesize\microtypesetup{protrusion=false}
\setlength{\tabcolsep}{4pt}
\renewcommand{\arraystretch}{1.14}
\begin{tabular*}{\textwidth}{@{\extracolsep{\fill}}L{0.18\textwidth}L{0.13\textwidth}rrL{0.50\textwidth}@{}}
\toprule
\textbf{Verification Queue} & \textbf{Verdict} & \textbf{Claims} & \textbf{Share (\%)} & \textbf{Operational Criterion, Source Split, and Dominant Physical Causes} \\
\midrule
\multirow{7}{=}{\textbf{Existing buildings}\\[1pt] 29,845 usable\\[1pt] (155 ingest exclusions)}
& Supported & 20,318 & 68.1 & Visible building matches mapped footprint location and roof extent. \\
& Misaligned & 1,520 & 5.1 & Structure present but shifted or reshaped: rigid offset (1,031), outline mismatch (259), parcel merge (209). \\
& Contradicted & 674 & 2.3 & No building present at footprint: absent building (651), non-building structure (13). \\
& Unverifiable & 7,333 & 24.6 & Insufficient visual clarity: optical blur (1,892), low resolution (1,594), tile-edge clipping (1,457), tree canopy (1,439), deep shadow (701). \\
\midrule
\multirow{5}{=}{\textbf{Candidate omissions}\\[1pt] 12,468 usable\\[1pt] (32 ingest exclusions)}
& Confirmed missing & 2,698 & 21.6 & Genuine unmapped building verified outside the four-pixel map tolerance buffer. \\
& Rejected proposal & 7,169 & 57.5 & Extractor false alarm: roof-edge spillover from mapped buildings (5,542; 77.3\%), non-building surface clutter (1,588; 22.2\%), mask adhesion (19). \\
& Unverifiable & 2,601 & 20.9 & Ambiguous visual evidence: tile-edge clipping (1,055), low resolution (1,028), deep shadow (190), tree canopy (180), scene misregistration (110). \\
\midrule
\multirow{7}{=}{\textbf{Road segments}\\[1pt] 5,480 usable\\[1pt] (20 ingest exclusions)}
& Supported & 4,813 & 87.8 & Visible road corridor follows the mapped centerline trajectory. \\
& Misaligned & 108 & 2.0 & Corridor visible but displaced or misshaped: trajectory distortion (63), rigid offset (44). \\
& Contradicted & 130 & 2.4 & No road corridor present: absent road surface (111), demolished or closed alignment (19). \\
& Unverifiable & 429 & 7.8 & Corridor obscured: tree canopy occlusion (263), low resolution (78), tile-edge clipping (48). \\
\midrule
\multirow{6}{=}{\textbf{Road junctions}\\[1pt] 1,993 usable$^{\star}$\\[1pt] (989 OSM / 1,004 model)}
& Supported & 700 & 35.1 & Incident branches visibly connect at grade: existing OSM junctions 567 (57.3\%), SAM-Road proposals 133 (13.2\%). \\
& Misaligned & 270 & 13.5 & Branches exist but node is displaced or grade-separated: OSM 85 (8.6\%), SAM-Road 185 (18.4\%); misplaced junction node (269). \\
& Contradicted & 890 & 44.7 & No intersection visible at candidate location: OSM 251 (25.4\%), SAM-Road 639 (63.6\%); absent junction (890). \\
& Unverifiable & 133 & 6.7 & Intersection obscured: OSM 86 (8.7\%), SAM-Road 47 (4.7\%); tree canopy (80), optical blur (37). \\
\bottomrule
\end{tabular*}\\[3pt]
{\raggedright\footnotesize $^{\star}$Seven of the 2,000 reviewed junction tasks were excluded due to tile-boundary ingest errors; the 1,004 SAM-Road proposals comprise 1,001 standard graph nodes and three fallback candidates.\par}
\end{table*}

\section{The OpenMapTrust Benchmark: Protocol, Multi-Sensor Curation, and Failure Causes}
\label{sec:benchmark}

\subsection{Problem Formulation: Decoupling Visible Agreement from Change Timing}
\label{subsec:protocol-formulation}

Each benchmark instance pairs a geographic claim $c_i$ with co-registered EO
evidence $E_i$. A claim $c_i$ comprises a persistent map or candidate
identifier, a planar vector geometry $\mathcal{G}_i$ representing a building
polygon, candidate omission region, inter-junction road polyline, or road
junction node, a claim queue index $\tau_i$, and a vector snapshot timestamp
$t_c$. The paired evidence $E_i$ consists of an orthorectified RGB scene
$\mathbf{X}_s$ with ground sampling distance $g_s$ and acquisition timestamp
metadata $t_e$. A human auditor or automated verifier assigns an observational
verdict $y_i \in \mathcal{Y}_{\tau_i}$ together with calibrated class
probabilities $\hat{\mathbf{p}}_i$. Every human audit that flags a discrepancy
or abstains as inconclusive also records a mandatory physical failure reason
$r_i$, a three-level annotator certainty rating (high, medium, or low), and
active inspection duration.

Temporal ambiguity is a central obstacle in open-map quality assessment. Unlike
curated bi-temporal satellite time series that track construction dates across
repeated overpasses~\cite{vanetten2021sn7,chen2022bit}, public national aerial
and community drone orthophotos usually provide a single snapshot whose flight
date may be imprecise or unlisted. When an archived orthophoto shows bare ground
inside a mapped building polygon, causal annotation rules force labelers to
guess whether the map is outdated or the building was erected after image
capture. From a single image, however, post-capture construction ($t_e < t_c$)
is visually indistinguishable from pre-capture demolition that has not yet been
removed from the map ($t_e > t_c$). OpenMapTrust resolves this ambiguity by
separating visible physical agreement from change timing: verdicts record
strictly what is observable between $\mathcal{G}_i$ and $\mathbf{X}_s$. When no
structure is visible inside a building footprint, the verdict is
\emph{contradicted} with physical cause \emph{absent building}, regardless of
when the parcel changed. When tree canopy, deep shadow, optical blur, or coarse
resolution prevents reliable visual judgment, the required verdict is
\emph{unverifiable}. Acquisition date specificity is tracked independently
across three provenance grades (exact capture date, multi-year source range, or
unlisted date) for stratified analysis.

Applicable to any open vector catalog, OpenMapTrust-v1 instantiates existing
map claims on OpenStreetMap across the two core built-environment layers in
open-map quality studies~\cite{haklay2010,neis2012street,fan2014munich}:
buildings (42,500 reviewed; 42,313 usable) and roads (7,500 reviewed; 7,473
usable). To evaluate both existing map errors and extractor-proposed omissions
without conflating opposite error directions, these layers form four
verification queues, detailed in Fig.~\ref{fig:taxonomy-reasons} and
Table~\ref{tab:verdict-protocol}:
\begin{itemize}
\item \textbf{Existing buildings} (29,845 usable claims): evaluates whether
mapped building footprints correspond to visible structures and align with roof
boundaries across extractor-support strata.
\item \textbf{Candidate building omissions} (12,468 usable claims): evaluates
residual building detections outside a four-pixel buffer around existing mapped
polygons, distinguishing genuine unmapped roofs from false extractor proposals.
\item \textbf{Road segments} (5,480 usable claims): evaluates finite
inter-junction road centerlines for visible corridor presence and geometric
alignment.
\item \textbf{Road junctions} (1,993 usable claims): evaluates at-grade
intersection connectivity across a balanced sample of 989 existing mapped OSM
junctions and 1,004 candidate graph nodes proposed by SAM-Road under a unified
visual criterion.
\end{itemize}
Tasks affected by corrupted image tiles or out-of-bounds geometries account for
only 214 of the 50,000 reviewed claims and are excluded prior to evaluation.

\begin{figure*}[t]
\centering
\includegraphics[width=\textwidth]{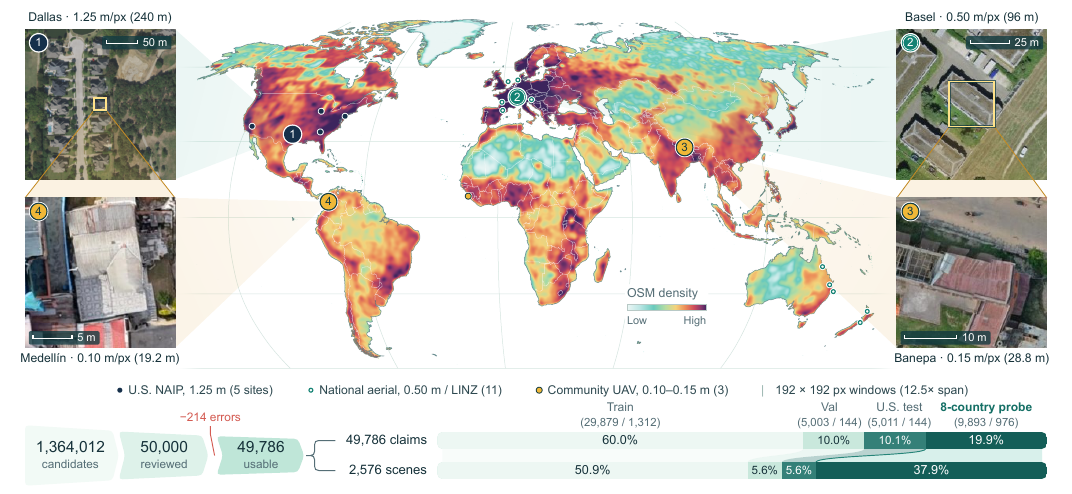}
\caption{Geographic distribution, cross-sensor ground-sampling spectrum, and
scene-disjoint curation pipeline of OpenMapTrust-v1. Center map plots all 19
study regions across nine countries over global OpenStreetMap node density,
distinguishing five U.S.\ aerial core sites at 1.25~m/pixel, 11 international
national aerial sites at 0.50~m/pixel, and three community drone sites at
0.10--0.15~m/pixel. Flanking 192-pixel crops from Dallas, Basel, Banepa, and
Medell\'in illustrate the 12.5-fold span in physical ground coverage at fixed
pixel dimensions, with inset gold boxes projecting the smaller footprint onto
the coarser view above. The bottom track traces candidate filtering from 1.36
million proposals to 49,786 audited claims and their allocation across strictly
non-overlapping training, validation, in-domain test, and eight-country
transfer scenes.}
\label{fig:corpus-geography}
\end{figure*}

\begin{figure}[t]
\centering
\fbox{\begin{minipage}{0.93\columnwidth}
\footnotesize
\textbf{SIDEBAR 1: SEPARATING CANDIDATE PROPOSALS FROM HUMAN VERDICTS}\\[0.4em]
Automated segmentation and road-graph extractors assemble 1,364,012 localized
candidates across 2,600 scenes, including 288,700 unmapped building regions and
SAM-Road junction proposals that carry no prior map identifier. Using learned
proposal networks establishes an explicit evaluation boundary: structures
missed by both extractors, such as sub-meter garden sheds or forest footpaths,
do not enter the candidate pool, so OpenMapTrust evaluates verification
accuracy on \emph{extractor-discoverable candidates} rather than unconditional
map completeness.\\[0.4em]
To keep human annotations independent of proposal-network artifacts, all
candidate masks and graph nodes are hidden by default upon task load in the
review interface, and stratified quota sampling spans high-, medium-, and
low-agreement tiers across every region.
\end{minipage}}
\end{figure}

To connect individual object audits with district-scale quality monitoring while
preserving full traceability to underlying map identifiers, we roll object
verdicts up into three summary outcome sets: visually consistent claims
$\mathcal{Y}_{\mathrm{sup}}$ (supported existing features and rejected omission
proposals), actionable map discrepancies $\mathcal{Y}_{\mathrm{def}}$
(contradicted or misaligned map features and confirmed missing buildings), and
inconclusive claims $\mathcal{Y}_{\mathrm{unv}}$. For any spatial unit $A$
containing $N_A$ audited claims indexed by $\mathcal{C}_A$, with $N_{A,g}$
claims falling in outcome group $g \in \{\mathrm{sup}, \mathrm{def}, \mathrm{unv}\}$,
the empirical outcome rate $\pi_g(A)$ and calibrated model estimate
$\hat{\pi}_g(A)$ are given by
\begin{equation}
\pi_g(A) = \frac{N_{A,g}}{N_A}, \qquad
\hat{\pi}_g(A) = \frac{1}{N_A}\sum_{i \in \mathcal{C}_A} \sum_{k \in \mathcal{Y}_g} \hat{p}_{i,k},
\label{eq:area-trust}
\end{equation}
complemented by a top-1 class plug-in estimate $\hat{\pi}_g^{\mathrm{hard}}(A)$.

\subsection{Multi-Sensor Curation, Dual-Viewport Auditing, and the Eight-Country Probe}
\label{subsec:curation-and-probe}

\begin{table*}[t]
\caption{OpenMapTrust-v1 scene-disjoint partitions, temporal provenance, and human audit telemetry.}
\label{tab:corpus-splits}
\centering
\footnotesize\microtypesetup{protrusion=false}
\setlength{\tabcolsep}{4.5pt}
\renewcommand{\arraystretch}{1.12}
\begin{tabular*}{\textwidth}{@{\extracolsep{\fill}}L{114pt}L{196pt}R{64pt}R{44pt}R{54pt}@{}}
\toprule
\multicolumn{5}{@{}l}{\textbf{A. Scene-Disjoint Benchmark Partitions and Temporal Provenance}} \\
\midrule
\textbf{Partition} & \textbf{Geographic Scope and Protocol Role} & \textbf{Date Grade} & \textbf{Claims} & \textbf{Scenes} \\
\midrule
Reviewed queue & 19 study regions across 9 countries, full human audit & Mixed$^{\star}$ & 50,000 & 2,583 \\
Usable benchmark & Excluding 214 tile-ingest errors, evaluation manifest & Mixed & 49,786 & 2,576 \\
U.S.\ training & 5 U.S.\ regions (1.25~m/pixel), linear probe fitting & Exact date & 29,879 & 1,312 \\
U.S.\ validation & 5 U.S.\ regions, early stopping and temperature $T_\tau$ & Exact date & 5,003 & 144 \\
U.S.\ in-domain test & 5 U.S.\ regions, matched national aerial evaluation & Exact date & 5,011 & 144 \\
Eight-country probe & 14 regions across 8 countries, zero-shot transfer & Range / Unlisted & 9,893 & 976 \\
\midrule
\multicolumn{5}{@{}l}{\textbf{B. Human Audit Telemetry Across Verification Queues ($N=49,786$ Usable Claims)}} \\
\midrule
\textbf{Verification Queue} & \textbf{Certainty Share: High / Medium / Low (\%)} & \textbf{Usable Claims} & \textbf{Median (s)} & \textbf{IQR (s)} \\
\midrule
Existing buildings & \tpair{47.8}{29.7}{22.5} & 29,845 & 1.88 & 0.71--3.29 \\
Candidate omissions & \tpair{56.6}{36.4}{7.0} & 12,468 & 2.95 & 1.66--5.45 \\
Road segments & \tpair{84.4}{8.6}{7.1} & 5,480 & 1.15 & 0.79--2.86 \\
Road junctions & \tpair{42.0}{41.7}{16.2} & 1,993 & 3.45 & 2.23--6.19 \\
\midrule
\textbf{All usable claims} & \tpair{\textbf{53.8}}{\textbf{29.5}}{\textbf{16.7}} & \textbf{49,786} & \textbf{2.10} & \textbf{1.01--3.88} \\
\bottomrule
\end{tabular*}\\[3pt]
{\raggedright\footnotesize $^{\star}$Across the 50,000 reviewed tasks, capture-date metadata comprise 40,000 exact dates (1,600 scenes), 2,999 multi-year source ranges (297 scenes), and 7,001 unlisted dates (686 scenes).\par}
\end{table*}

\begin{table*}[t]
\caption{Geographic composition, ground sampling distance, temporal provenance, and upstream license terms of the 14-region eight-country transfer probe.}
\label{tab:probe-sources}
\centering
\footnotesize\microtypesetup{protrusion=false}
\setlength{\tabcolsep}{2.8pt}
\renewcommand{\arraystretch}{1.13}
\begin{tabular*}{\textwidth}{@{\extracolsep{\fill}}lllrrcll@{}}
\toprule
\textbf{Study Region(s)} & \textbf{Country} & \textbf{Imagery Source} & \textbf{Claims} & \textbf{Scenes} & \textbf{GSD (m/px)} & \textbf{Date Grade} & \textbf{Upstream License} \\
\midrule
Lyon and Toulouse (2)$^{\star}$ & France & IGN France Ortho & 2,000 & 200 & 0.50 & Unlisted & Licence Ouverte 2.0 \\
Auckland and Wellington (2)$^{\star}$ & New Zealand & LINZ Data Service & 1,997 & 185 & Unlisted$^{\dagger}$ & Unlisted & CC BY 4.0 \\
Basel and Zurich (2)$^{\star}$ & Switzerland & swisstopo SWISSIMAGE & 1,514 & 150 & 0.50 & Unlisted & swisstopo OGD \\
Eindhoven and Utrecht (2)$^{\star}$ & Netherlands & PDOK Aerial Ortho & 1,484 & 150 & 0.50 & Unlisted & PDOK Open Data \\
Medell\'in & Colombia & OpenAerialMap UAV & 756 & 75 & 0.10 & Range (2025--26) & CC BY 4.0 \\
Banepa & Nepal & OpenAerialMap UAV & 711 & 71 & 0.15 & Range (2022) & CC BY 4.0 \\
Freetown & Sierra Leone & OpenAerialMap UAV & 705 & 72 & 0.15 & Range (2025) & CC BY-SA 4.0 \\
Queensland urban trio (3)$^{\star}$ & Australia & State of Queensland & 726 & 73 & 0.50 & Range (2022) & CC BY 4.0 \\
\midrule
\textbf{Probe Total (14 regions)} & \textbf{8 countries} & \textbf{6 program archives} & \textbf{9,893} & \textbf{976} & \textbf{0.10--0.50} & \textbf{2,898 R / 6,995 U} & \textbf{Verified per scene} \\
\bottomrule
\end{tabular*}\\[3pt]
{\raggedright\footnotesize $^{\star}$Per-city usable claims and scenes: Lyon (1,000 / 100), Toulouse (1,000 / 100); Auckland (997 / 96), Wellington (1,000 / 89); Basel (755 / 75), Zurich (759 / 75); Eindhoven (742 / 75), Utrecht (742 / 75); Brisbane (242 / 25), Gold Coast (242 / 25), and Townsville (242 / 23). $^{\dagger}$Per-scene GSD was not preserved during upstream assembly for the 185 usable New Zealand aerial scenes.\par}
\end{table*}

Constructing a map-verification corpus at scale requires balancing two
competing sampling biases. Uniform random sampling in well-mapped cities yields
almost exclusively valid roofs, whereas sampling only disagreements between the
existing map and an automated detector floods human reviewers with noisy
extractor artifacts,
as discussed in Sidebar~1. We therefore employ two established extraction
networks, an OpenEarthMap building segmentation model~\cite{xia2023openearthmap}
and the CityScale checkpoint of SAM-Road~\cite{hetang2024samroad}, solely to
assemble a stratified candidate pool of 1,364,012 localized objects across
2,600 scenes in 19 study regions, illustrated at the bottom of
Fig.~\ref{fig:corpus-geography}. The building pool contains 833,062 existing
OSM polygons and 288,700 unmapped building proposals extracted outside a
four-pixel OSM buffer; the road pool contains 91,045 inter-junction OSM road
segments across 500 road-bearing scenes and 151,205 junction candidates
combining mapped OSM topology nodes with SAM-Road graph vertices. Deterministic
quota sampling selects 50,000 review tasks across high-, medium-, and
low-agreement strata while enforcing an equal split between mapped and proposed
road junctions and capping tasks per scene so dense city centers cannot
dominate any partition.

To prevent vector overlays from obscuring roof or road edges during human
inspection, all 50,000 tasks were audited in a synchronized dual-viewport
workstation that pairs an unmarked overhead crop on the left with the vector
overlay on the right while enforcing valid queue, verdict, and reason
combinations in accordance with dataset quality-management best
practices~\cite{klie2024annotation}. Annotation telemetry across the 49,786
usable claims reflects substantive visual effort, as summarized in
Table~\ref{tab:corpus-splits}: median active inspection time is 2.10~s overall
with an interquartile range of 1.01--3.88~s, rising from 1.15~s on unambiguous
road segments (84.4\% high certainty) to 2.95~s on candidate building omissions
and 3.45~s on multi-branch road junctions (42.0\% high certainty).

All benchmark splits are strictly \emph{scene-disjoint} so no orthophoto tile
ever appears in more than one partition, as outlined in
Table~\ref{tab:corpus-splits}A and Fig.~\ref{fig:corpus-geography}:
\begin{itemize}
\item \textbf{U.S.\ aerial core} (39,893 usable claims across 1,600 scenes):
drawn from five U.S.\ regions covering Atlanta, Chicago, Dallas, Philadelphia,
and western UTM Zone~11 using $512\times512$ USDA National Agriculture Imagery
Program (NAIP) aerial orthophotos at 1.25~m/pixel with exact single-day capture
dates from 2019 to 2021~\cite{bastani2023satlas,usdaNAIP}. Scenes are stratified
by region and building density into training (29,879 claims), validation
(5,003), and in-domain test (5,011) partitions.
\item \textbf{Eight-country zero-shot transfer probe} (9,893 usable claims
across 976 scenes): all 14 international study areas from six national and
community open-imagery archives, detailed in
Table~\ref{tab:probe-sources}~\cite{xia2023openearthmap,oam}, are held out
entirely for zero-shot evaluation. This probe stresses cross-domain
generalization across three axes: a 12.5-fold resolution jump from 0.50~m/pixel
national aerial surveys in France, the Netherlands, Switzerland, Australia, and
New Zealand down to 0.10--0.15~m/pixel community UAV mosaics in Medell\'in,
Banepa, and Freetown; contrasting urban morphology spanning European masonry
blocks and dense corrugated-metal hillside settlements; and more than double the
base rate of actionable map defects, rising from 7.76\% in U.S.\ testing
(389 of 5,011 claims) to 17.00\% across the international probe (1,682 of 9,893
claims), consistent with documented global disparities in crowd-mapped building
and attribute completeness~\cite{herfort2023completeness,biljecki2023quality}.
\end{itemize}

\subsection{Exploratory Insights: What 50,000 Audits Reveal About Map Discrepancies}
\label{subsec:eda-insights}

\begin{table*}[t]
\caption{Architectural and pretraining specifications of the 13 frozen foundation models evaluated in OpenMapTrust ($D$: single-region embedding dimension; $4D$: concatenated spatial probe width).}
\label{tab:backbone-config}
\centering
\footnotesize\microtypesetup{protrusion=false}
\setlength{\tabcolsep}{2.5pt}
\renewcommand{\arraystretch}{1.14}
\begin{tabular*}{\textwidth}{@{\extracolsep{\fill}}llL{0.232\textwidth}crrrl@{}}
\toprule
\textbf{Paradigm} & \textbf{Encoder} & \textbf{Backbone and Pretraining Corpus} & \textbf{Stride / $\kappa$} & \textbf{Window} & \textbf{Dim.\ $D$} & \textbf{Params} & \textbf{Conditioning and Normalization} \\
\midrule
\multirow{9}{*}{\textbf{G1: EO Masked}}
& Clay v1.5~\cite{clay2024v15} & ViT-L/8; NAIP, LINZ (0.6--1~m) \& Sentinel MAE & \makebox[1.1em][r]{8} / $4\times$ & 512~px & 1,024 & 311M & RGB $\lambda$ + scene GSD \\
& TerraMind 1.0~\cite{jakubik2025terramind} & ViT-B/16; TerraMesh multimodal (10~m S2 anchor) & \makebox[1.1em][r]{16} / $4\times$ & 512~px & 768 & 86M & Sentinel-2 L2A modality token \\
& Scale-MAE~\cite{reed2023scalemae} & ViT-L/16; fMoW RGB (0.3--1~m) GSD-aware MAE & \makebox[1.1em][r]{16} / $4\times$ & 512~px & 1,024 & 304M & ImageNet $(\mu,\sigma)$ \\
& DOFA~\cite{xiong2024dofa} & ViT-L/16; 1--30~m multi-sensor spectral hypernet & \makebox[1.1em][r]{16} / $4\times$ & 512~px & 1,024 & 304M & RGB $\lambda$ ($0.665,0.56,0.49\,\mu$m) \\
& Copernicus-FM~\cite{wang2025copernicusfm} & ViT-L/16; 10--60~m spectral and area hypernet & \makebox[1.1em][r]{16} / $4\times$ & 512~px & 1,024 & 304M & Spectral $(\lambda,\Delta\lambda)$ + patch area \\
\midrule
\multirow{3}{*}{\textbf{G2: Orbital SSL}}
& DINOv3-SAT~\cite{simeoni2025dinov3} & ViT-L/16; SAT-493M (493M 0.6~m satellite tiles) & \makebox[1.1em][r]{16} / $4\times$ & 512~px & 1,024 & 304M & SAT-493M $(\mu,\sigma)^{\ddagger}$ \\
& SkySense-HR~\cite{guo2024skysense} & Swin-v2-H; sub-meter multi-granularity contrastive & \makebox[1.1em][r]{32} / $8\times$ & 512~px & 2,816 & 654M & ImageNet $(\mu,\sigma)$, Stage-4 grid \\
\midrule
\multirow{3}{*}{\textbf{G3: Open SSL}}
& DINOv3-Web~\cite{simeoni2025dinov3} & ViT-L/16; LVD-1689M (1.69B multi-scale web images) & \makebox[1.1em][r]{16} / $4\times$ & 512~px & 1,024 & 304M & ImageNet $(\mu,\sigma)$ \\
& DINOv2~\cite{oquab2023dinov2} & ViT-L/14; LVD-142M curated web self-distillation & \makebox[1.1em][r]{14} / $4\times$ & 518~px & 1,024 & 304M & ImageNet $(\mu,\sigma)$ \\
\midrule
\multirow{3}{*}{\textbf{G4: Map \& Seg.}}
& SatlasPretrain~\cite{bastani2023satlas} & Swin-B (4--16~px pyramid); 0.5--1~m vector labels & \makebox[1.1em][r]{16} / $4\times$ & 512~px & 512 & 88M & Linear $[0,1]$ RGB scaling \\
& SAM 3~\cite{carion2025sam3} & ViT-32L/14; 1B-mask promptable segmentation & \makebox[1.1em][r]{14} / $4\times$ & 1,008~px & 1,024 & 450M & $[-1,1]$ RGB, 1008~px RoPE \\
\midrule
\multirow{3}{*}{\textbf{G5: Vis.--Lang.}}
& SigLIP 2~\cite{tschannen2025siglip2} & ViT-L/16; WebLI text contrast + local distillation & \makebox[1.1em][r]{16} / $4\times$ & 512~px & 1,024 & 303M & $[-1,1]$ RGB scaling \\
& RemoteCLIP~\cite{liu2024remoteclip} & ViT-L/14; EO global image--caption contrast & \makebox[1.1em][r]{14} / $4\times$ & 518~px & 1,024 & 304M & CLIP $(\mu,\sigma)$ \\
\bottomrule
\end{tabular*}\\[3pt]
{\raggedright\footnotesize $^{\ddagger}$Native SAT-493M normalization uses $\mu=[0.430,0.411,0.296]$ and $\sigma=[0.213,0.156,0.143]$; ImageNet-normalized DINOv3-SAT is also tested as a preprocessing control in Section~\ref{sec:results}. Sliding windows use zero overlap except DINOv2 and RemoteCLIP (step 504~px) and SAM~3 (step 980~px).\par}
\end{table*}

Analysis of the 21,257 usable claims carrying physical failure annotations
across 30 observed reason codes uncovers three structural properties of
real-world map verification, visible in Fig.~\ref{fig:taxonomy-reasons} and
Table~\ref{tab:verdict-protocol}:
\begin{enumerate}
\item \textbf{One in five claims cannot be resolved visually from a single
overhead image.} Inconclusive verdicts represent 21.1\% of the entire benchmark
(10,496 claims), driven primarily by insufficient spatial resolution at 25.7\%,
tile-edge clipping at 24.4\%, optical blur at 18.7\%, tree canopy occlusion at
18.7\%, and deep building or terrain shadow at 9.0\%. Any binary verification
pipeline lacking an explicit abstention option~\cite{geifman2017selective,ghamisi2025responsible}
is forced to guess on roughly a fifth of operational queries.
\item \textbf{Raw disagreements between maps and extractors are dominated by
extractor spillover and valid low-support map features.} Among the 7,169
rejected building omission proposals, 77.3\% arise from segmentation masks
spilling beyond the four-pixel buffer of an already mapped
roof~\cite{maggiori2017inria,girard2021framefield}, while 22.2\% fall on
non-building surfaces such as courtyards, parking lots, or shipping containers.
Road junctions display a parallel asymmetry: 57.3\% of existing OSM junctions
(567 of 989) are visibly supported, whereas 63.6\% of SAM-Road candidate nodes
(639 of 1,004) correspond to no physical intersection and 18.4\% are displaced,
reflecting topological over-generation in single-shot road-graph
decoders~\cite{he2020sat2graph,hetang2024samroad}. Even within low-support
strata where extractors disagree strongly with the map, 51.2\% of mapped buildings
and 80.5\% of mapped road segments remain visibly valid, even though that same
stratum concentrates 92.4\% (220 of 238) of all road-segment defects. Raw
extractor discrepancies therefore cannot be applied directly as automated map
edits.
\item \textbf{International archives concentrate coordinate-registration drift
while rigid translations dominate building shape errors.} Across the corpus,
95.5\% of scene-wide misregistration cases (341 of 357) occur in the
eight-country transfer probe, reflecting heterogeneous orthorectification and
local geodetic datums~\cite{mnih2010roads}. Among misaligned existing buildings,
rigid translational offset accounts for 67.8\% (1,031 of 1,520), far exceeding
outline shape mismatch at 17.0\% and suburban multi-house parcel merges at
13.8\%, corroborating cadastral footprint audits that trace most positional
discrepancies in community maps to shifted historical basemaps rather than
malformed building outlines~\cite{girres2010,fan2014munich}.
\end{enumerate}

\section{Unified Evaluation Protocol for Foundation Models}
\label{sec:protocol}

\subsection{Evaluated Model Zoo Across Five Remote-Sensing Paradigms}
\label{subsec:model-zoo}

We evaluate 13 open-weight foundation models spanning the five operational
paradigms defined in Section~\ref{subsec:fm-taxonomy}, with full architectural
specifications listed in Table~\ref{tab:backbone-config}: five G1 masked or
physics-conditioned EO models (Clay~v1.5, TerraMind~1.0, Scale-MAE, DOFA, and
Copernicus-FM), two G2 discriminative self-supervised EO models (DINOv3-SAT and
SkySense-HR), two G3 open-world multi-scale self-distilled models (DINOv3-Web
and DINOv2), two G4 dense map or boundary supervised models (SatlasPretrain and
SAM~3), and two G5 vision--language contrastive models (SigLIP~2 and
RemoteCLIP). Every backbone remains strictly frozen under its native input
normalization, wavelength or resolution conditioning, and window size so
observed performance differences isolate pretrained representation quality.
First-generation CNN and early masked autoencoder references, namely ImageNet
ResNet-50~\cite{he2016resnet} and fMoW SatMAE~\cite{cong2022satmae}, are
included in the companion code release for historical comparison.

\subsection{Parameter-Free Spatial Linear Probing and Shortcut Controls}
\label{subsec:adapter-and-shortcuts}

Following established foundation-model benchmarking
practice~\cite{lacoste2023geobench,marsocci2024pangaea} and dense representation
probing~\cite{oquab2023dinov2,simeoni2025dinov3}, our readout introduces
zero learnable spatial parameters so heavy task decoders cannot mask
representation weaknesses. To preserve true object scale and boundary alignment,
features are pooled directly in native scene coordinates. Each orthophoto
$\mathbf{X}_s$ is encoded in aligned windows, stitched into a scene feature map
$\mathbf{F}_s \in \mathbb{R}^{H_f \times W_f \times D}$, and bilinearly
upsampled onto lattice $\Omega_s$ by factor $\kappa = 4$, or $\kappa = 8$ for
Stage-4 SkySense-HR, guaranteeing at least four-pixel spatial sampling for
every encoder. Rasterizing claim geometry $\mathcal{G}_i$ onto $\Omega_s$
defines a binary interior target mask $\mathcal{M}_i^{\mathrm{tgt}}$ with a
minimal stroke width for polylines and junction points, together with an
exterior 12-meter Euclidean neighborhood ring mask
$\mathcal{M}_i^{\mathrm{ring}}$ covering all outside pixels within 12~m of the
target boundary, converted to pixels via scene GSD $g_s$ or a 0.50~m/pixel
default when $g_s$ is unlisted. Masked average pooling extracts three regional
embeddings and one boundary-contrast vector concatenated into
$\mathbf{z}_i \in \mathbb{R}^{4D}$:
\begin{equation}
\begin{aligned}
\mathbf{z}_i^{(m)} &= \frac{\sum_{u \in \Omega_s} \mathcal{M}_i^{(m)}(u)\,\tilde{\mathbf{F}}_s(u)}{\sum_{u \in \Omega_s} \mathcal{M}_i^{(m)}(u) + \varepsilon}, \\
\mathbf{z}_i &= \big[\mathbf{z}_i^{\mathrm{tgt}};\, \mathbf{z}_i^{\mathrm{ring}};\, \mathbf{z}_i^{\mathrm{glb}};\, \mathbf{z}_i^{\mathrm{tgt}}-\mathbf{z}_i^{\mathrm{ring}}\big],
\end{aligned}
\label{eq:mask-pooling}
\end{equation}
for $m \in \{\mathrm{tgt}, \mathrm{ring}, \mathrm{glb}\}$ where
$\mathcal{M}_i^{\mathrm{glb}}(u) \equiv 1$ pools the entire tile. Because every
claim inside a scene shares the exact same global vector
$\mathbf{z}_i^{\mathrm{glb}}$, fitting a linear classifier to
$\mathbf{z}_i^{\mathrm{glb}}$ alone provides an unlocalized scene-prior control
that measures how much apparent accuracy stems from tile-wide blur, illumination,
or building density without inspecting the queried object.

Each verification queue $\tau$ applies an independent parameter-free layer
normalization followed by a linear head
$\mathbf{o}_i = \mathbf{W}_\tau \mathrm{LN}(\mathbf{z}_i) + \mathbf{b}_\tau$.
To prevent majority supported features from overwhelming rare defect classes
while leaving test-time class priors untouched, each head minimizes
inverse-frequency class-weighted cross-entropy over the U.S.\ training split
$\mathcal{D}_\tau^{\mathrm{tr}}$, followed by single-parameter temperature
calibration $T_\tau$~\cite{guo2017calibration} fitted via L-BFGS strictly on
U.S.\ validation logits $\mathcal{D}_\tau^{\mathrm{val}}$:
\begin{equation}
\begin{gathered}
\mathcal{L}_\tau = -\frac{1}{|\mathcal{D}_\tau^{\mathrm{tr}}|}\sum_{i \in \mathcal{D}_\tau^{\mathrm{tr}}} w_{\tau, y_i}\log \frac{\exp(o_{i, y_i})}{\sum_k \exp(o_{i,k})}, \\[3pt]
\hat{\mathbf{p}}_i = \mathrm{softmax}\!\left(\frac{\mathbf{o}_i}{T_\tau}\right),
\end{gathered}
\label{eq:weighted-ce-temp}
\end{equation}
with inverse class weights
$w_{\tau,k} = |\mathcal{D}_\tau^{\mathrm{tr}}| / (K_\tau N_{\tau,k}^{\mathrm{tr}})$
across $K_\tau \in \{3,4\}$ verdict states. Every probe trains for up to 60
epochs under AdamW with learning rate $10^{-3}$, weight decay $10^{-4}$, batch
size 512, and validation Macro-F1 early-stopping patience of eight epochs across
three random seeds.

\begin{table*}[t]
\caption{Master verification benchmark across five remote-sensing foundation-model paradigms under standardized spatial linear probing (three-seed mean $\pm$ standard deviation), alongside preprocessing, unlocalized scene-prior, and image-blind controls.}
\label{tab:main-benchmark}
\centering
\footnotesize\microtypesetup{protrusion=false}
\setlength{\tabcolsep}{3.5pt}
\renewcommand{\arraystretch}{1.09}
\begin{tabular*}{\textwidth}{@{\extracolsep{\fill}}llccccr@{}}
\toprule
& & \multicolumn{2}{c}{\textbf{U.S.\ In-Domain Test ($n=5,011$)}} & \multicolumn{2}{c}{\textbf{Eight-Country Probe ($n=9,893$)}} & \\
\cmidrule(lr){3-4}\cmidrule(lr){5-6}
\multirow{-2}{*}[-0.55ex]{\textbf{Paradigm / Foundation Model}} & \multirow{-2}{*}[-0.55ex]{\textbf{Backbone (Stride)}} & \textbf{Macro-F1} & \theadC{\textbf{ECE}\\\textbf{(Raw $\to$ Cal.)}} & \textbf{Macro-F1} & \theadC{\textbf{ECE}\\\textbf{(Raw $\to$ Cal.)}} & \multirow{-2}{*}[-0.55ex]{\theadR{\textbf{Transfer}\\\textbf{$\Delta$}}} \\
\midrule
G4: SatlasPretrain & Swin-B (/16) & \msd{\textbf{0.4977}}{\textbf{0.0081}} & \apair{0.0540}{0.0546} & \msd{0.3803}{0.0094} & \apair{0.1485}{0.1522} & $-0.1175$ \\
G4: SAM 3 & ViT-32L/14 (/14) & \msd{0.4781}{0.0085} & \apair{0.0563}{\textbf{0.0450}} & \msd{0.3987}{0.0207} & \apair{0.1247}{0.1187} & $-0.0794$ \\
\quad G4 paradigm mean & Dense map \& mask sup. & \mval{\textbf{0.4879}} & \apair{0.0551}{\textbf{0.0498}} & \mval{0.3895} & \apair{0.1366}{0.1355} & $-0.0984$ \\
\midrule
G3: DINOv3-Web & ViT-L/16 (/16) & \msd{0.4744}{0.0065} & \apair{0.0603}{0.0584} & \msd{\textbf{0.4638}}{\textbf{0.0062}} & \apair{0.0806}{0.0880} & $-0.0106$ \\
G3: DINOv2 & ViT-L/14 (/14) & \msd{0.4627}{0.0145} & \apair{0.0624}{0.0516} & \msd{0.4432}{0.0197} & \apair{0.0752}{0.0621} & $-0.0196$ \\
\quad G3 paradigm mean & Open-world multi-scale SSL & \mval{0.4686} & \apair{0.0614}{0.0550} & \mval{\textbf{0.4535}} & \apair{0.0779}{0.0750} & $-0.0151$ \\
\midrule
G2: DINOv3-SAT & ViT-L/16 (/16) & \msd{0.4755}{0.0038} & \apair{0.0662}{0.0559} & \msd{0.4191}{0.0182} & \apair{0.1001}{0.0868} & $-0.0564$ \\
G2: SkySense-HR & Swin-v2-H (/32) & \msd{0.4431}{0.0054} & \apair{0.0819}{0.0614} & \msd{0.3463}{0.0080} & \apair{0.2242}{0.1752} & $-0.0967$ \\
\quad G2 paradigm mean & Orbital EO discriminative SSL & \mval{0.4593} & \apair{0.0740}{0.0586} & \mval{0.3827} & \apair{0.1622}{0.1310} & $-0.0765$ \\
\midrule
G1: Clay v1.5 & ViT-L/8 (/8) & \msd{0.4762}{0.0128} & \apair{0.0484}{0.0488} & \msd{0.3590}{0.0010} & \apair{0.1099}{0.1001} & $-0.1172$ \\
G1: TerraMind 1.0 & ViT-B/16 (/16) & \msd{0.4541}{0.0129} & \apair{0.0753}{0.0610} & \msd{0.3375}{0.0073} & \apair{0.1670}{0.1392} & $-0.1166$ \\
G1: Scale-MAE & ViT-L/16 (/16) & \msd{0.4475}{0.0055} & \apair{0.0752}{0.0523} & \msd{0.3609}{0.0021} & \apair{0.1275}{0.1180} & $-0.0867$ \\
G1: DOFA & ViT-L/16 (/16) & \msd{0.4211}{0.0080} & \apair{0.0686}{0.0534} & \msd{0.3613}{0.0055} & \apair{0.0935}{0.0705} & $-0.0598$ \\
G1: Copernicus-FM & ViT-L/16 (/16) & \msd{0.4193}{0.0113} & \apair{0.0796}{0.0542} & \msd{0.3583}{0.0019} & \apair{0.1009}{0.0881} & $-0.0610$ \\
\quad G1 paradigm mean & EO masked \& physics priors & \mval{0.4437} & \apair{0.0694}{0.0539} & \mval{0.3554} & \apair{0.1198}{0.1032} & $-0.0883$ \\
\midrule
G5: SigLIP 2 & ViT-L/16 (/16) & \msd{0.4419}{0.0070} & \apair{0.0549}{0.0569} & \msd{0.4273}{0.0177} & \apair{0.0674}{0.0581} & $-0.0146$ \\
G5: RemoteCLIP & ViT-L/14 (/14) & \msd{0.4180}{0.0055} & \apair{0.0721}{0.0513} & \msd{0.4081}{0.0183} & \apair{0.0667}{\textbf{0.0504}} & $\mathbf{-0.0099}$ \\
\quad G5 paradigm mean & Vision--language alignment & \mval{0.4299} & \apair{0.0635}{0.0541} & \mval{0.4177} & \apair{0.0671}{\textbf{0.0542}} & $\mathbf{-0.0122}$ \\
\midrule
13-model suite mean & All five paradigms & \mval{0.4546} & \apair{0.0658}{0.0542} & \mval{0.3895} & \apair{0.1143}{0.1006} & $-0.0651$ \\
DINOv3-SAT (ImageNet norm.) & Normalization control & \msd{0.4761}{0.0008} & \apair{0.0660}{0.0556} & \msd{0.4234}{0.0050} & \apair{0.0928}{0.0788} & $-0.0527$ \\
\midrule
\multicolumn{7}{@{}l}{\textbf{Non-Localized and Image-Blind Controls}} \\
Unlocalized scene prior ($\mathbf{z}^{\mathrm{glb}}$)$^{\star}$ & 13-model mean & \mval{0.3356} & \apair{0.0937}{0.0619} & \mval{0.2183} & \apair{0.1654}{0.1328} & $-0.1173$ \\
Training class-frequency prior & No visual or metadata input & \mval{0.2112} & -- & \mval{0.2114} & -- & $+0.0002$ \\
Vector geometry only & 64-unit MLP (Linear$^{\dagger}$) & \mval{0.2928} & -- & \mval{0.2246} & -- & $-0.0682$ \\
Extractor mining statistics & 64-unit MLP (Linear$^{\dagger}$) & \mval{0.4197} & -- & \mval{0.2820} & -- & $-0.1377$ \\
Geometry + mining combined & 64-unit MLP (Linear$^{\dagger}$) & \mval{0.4064} & -- & \mval{0.2139} & -- & $-0.1925$ \\
\bottomrule
\end{tabular*}\\[3pt]
{\raggedright\footnotesize $^{\star}$Across the 13 frozen backbones, unlocalized scene-prior Macro-F1 ranges from 0.320 to 0.349 in-domain and from 0.173 to 0.246 on the eight-country probe. $^{\dagger}$Corresponding linear image-blind controls achieve 0.2621 / 0.1938 (geometry), 0.3685 / 0.2337 (mining), and 0.3803 / 0.1414 (combined) on U.S.\ test / probe.\par}
\end{table*}

\begin{figure*}[t]
\centering
\includegraphics[width=0.92\textwidth]{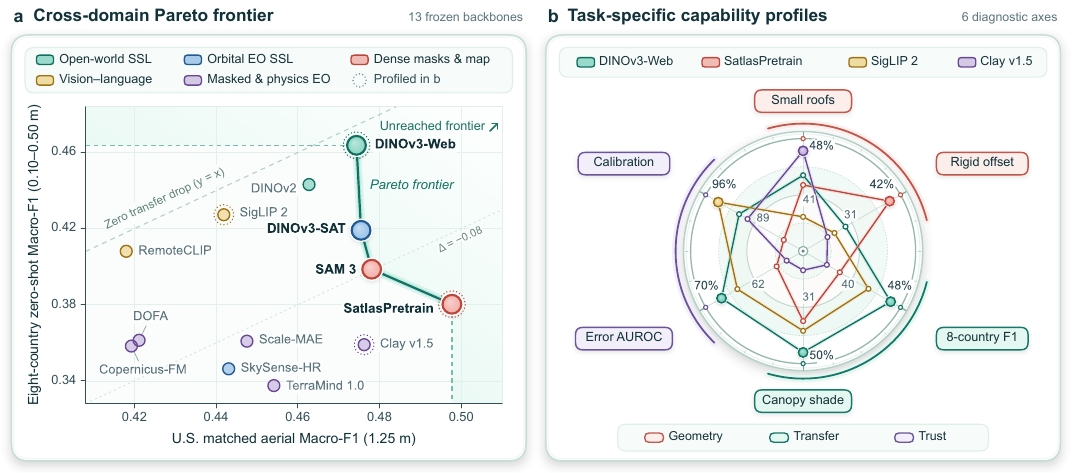}
\caption{Cross-domain accuracy frontier and multi-dimensional capability
profiles across frozen foundation models. (a)~In-domain U.S.\ aerial Macro-F1
versus zero-shot eight-country transfer Macro-F1 across all 13 backbones, where
the solid polyline connects the four Pareto-optimal models relative to the
equal-performance diagonal. (b)~Six-axis capability profile comparing
DINOv3-Web, SatlasPretrain, SigLIP~2, and Clay~v1.5 across fine geometric
acuity, cross-sensor transfer, and probabilistic trustworthiness, with radial
rings marking linear quartiles and solid dots indicating the leading model on
each axis.}
\label{fig:quantitative-summary}
\end{figure*}

To examine whether frozen features also encode \emph{why} a claim fails and
\emph{when} human reviewers hesitate, we train two auxiliary linear probe suites
on the same cached $\mathbf{z}_i$ embeddings under identical optimization and
calibration settings. First, \emph{physical-mechanism probes} fit a cross-queue
seven-way classifier over $N = 20,894$ reason-annotated claims covering absent
objects, rigid offsets, shape or topological mismatches, proposal edge
spillover, non-building clutter, canopy or shadow occlusion, and optical blur,
low resolution, or tile-edge clipping. All 357 scene-misregistration cases are
held out to test zero-shot attribution of tile-wide datum shifts, six ultra-rare
unmapped codes are omitted, and dedicated nine-way existing-building and
six-way omission reason heads provide fine-grained diagnostics. Second, a
\emph{human-certainty probe} predicts high, medium, or low annotator certainty
across all 49,786 usable claims, defining a supervised visual ambiguity score
$u_i^{\mathrm{sup}} = 1 - \hat{p}_i(\mathrm{high})$ alongside intrinsic
verdict entropy.

To audit nonvisual dataset shortcuts~\cite{northcutt2021confident,roscher2024datacentric},
we train seven image-blind baselines on the identical splits: a class-frequency prior predictor together with linear and
64-unit multilayer perceptron (MLP) classifiers fed with 11 vector-shape
descriptors (area, perimeter, compactness, vertex count, aspect ratio, and focus
scale), candidate-extractor metadata (proposal confidence, mask coverage ratio,
distance to nearest mapped feature, road length, and junction degree), and both
nonvisual feature sets combined.

\subsection{Evaluation Metrics: Accuracy, Calibration, and Auditing Utility}
\label{subsec:metrics}

Because overall accuracy masks minority defect recall and probability
misalignment in skewed geospatial tasks~\cite{ghamisi2025responsible}, we
evaluate models across four complementary criteria:
\begin{enumerate}
\item \textbf{Balanced multi-queue verification:} Unweighted Macro-F1 within
each verification queue, summarized by the unweighted mean across all four
queues so rare contradictions and misalignments carry equal standing alongside
supported features.
\item \textbf{Calibration and uncertainty quality:} Queue-averaged 15-bin
expected calibration error (ECE) before and after U.S.\ validation temperature
scaling, paired with normalized Shannon entropy across each queue's $K_\tau$
verdict classes:
\begin{equation}
\tilde{H}(\hat{\mathbf{p}}_i) = -\frac{1}{\log K_\tau}\sum_{k=1}^{K_\tau} \hat{p}_{i,k}\log \hat{p}_{i,k} \in [0, 1].
\label{eq:norm-entropy}
\end{equation}
We further report physical-mechanism Macro-F1, conditional reason grounding
$P(\hat{r}_i = r_i \mid \hat{y}_i = y_i)$ on correctly flagged non-supported
claims, and area under the receiver operating characteristic curve (AUROC) for
detecting model prediction errors and low-certainty human reviews using
$\tilde{H}(\hat{\mathbf{p}}_i)$ versus
$u_i^{\mathrm{sup}}$~\cite{hendrycks2017msp,gawlikowski2023uncertainty}.
\item \textbf{Human-in-the-loop triage and selective verification:} Ordering
test claims by calibrated defect probability
$s_i^{\mathrm{def}} = \sum_{k \in \mathcal{Y}_{\tau_i}^{\mathrm{def}}} \hat{p}_{i,k}$
and inspecting the top budget fraction $\alpha \in (0, 1]$ yields area under
the precision--recall curve (AUPRC), defect recall $\mathrm{Recall}(\alpha)$,
and review-efficiency lift relative to random inspection at base defect
prevalence $\pi_{\mathrm{def}}$:
\begin{equation}
\mathrm{Lift}(\alpha) = \frac{\mathrm{Precision}(\alpha)}{\pi_{\mathrm{def}}} = \frac{\mathrm{Recall}(\alpha)}{\alpha}.
\label{eq:triage-lift}
\end{equation}
We also evaluate selective verification accuracy at 50\% coverage by retaining
the half of claims with highest top-class confidence $\max_k \hat{p}_{i,k}$ and
referring the uncertain remainder to human review~\cite{geifman2017selective}.
\item \textbf{Scene-level trust aggregation:} Spearman rank correlation $\rho$
and mean absolute error (MAE) between predicted and empirical scene rates in
Eq.~\eqref{eq:area-trust} across all test tiles containing at least five claims
(144 U.S.\ and 945 international scenes).
\end{enumerate}

\section{Empirical Analysis: How Foundation Models Perceive Map Geometry and Trust}
\label{sec:results}

\subsection{Architecture, Supervision, and Scale Drive Cross-Domain Reversal}
\label{subsec:paradigm-reversal}

Table~\ref{tab:main-benchmark} and Fig.~\ref{fig:quantitative-summary}(a)--(b)
reveal a pronounced rank reversal between matched U.S.\ aerial evaluation and
zero-shot eight-country transfer. On 1.25~m U.S.\ orthophotos, G4 dense map and
boundary supervised encoders lead with a group-mean Macro-F1 of 0.4879, ahead
of G3 open-world self-distillation at 0.4686, G2 orbital EO self-supervision at
0.4593, G1 masked EO reconstruction at 0.4437, and G5 vision--language
alignment at 0.4299. Under zero-shot international transfer across 0.10--0.50~m
aerial and drone imagery, that hierarchy inverts: G3 rises to first place at
0.4535 and G5 moves to second at 0.4177, overtaking G4 at 0.3895, G2 at 0.3827,
and G1 at 0.3554. Across all 13 backbones, four models define the empirical
Pareto frontier in Fig.~\ref{fig:quantitative-summary}(a), namely
SatlasPretrain, SAM~3, DINOv3-SAT, and DINOv3-Web, while the upper-right regime
combining peak national-survey acuity with lossless cross-sensor transfer
remains unreached. Multi-axis profiling in
Fig.~\ref{fig:quantitative-summary}(b) underscores why no single backbone
dominates: fine geometric precision, cross-sensor transfer, error-aware
entropy, and probability calibration peak in distinct architectural families.

\begin{table*}[t]
\caption{Spatial pooling ablation on DINOv2 and stratified Macro-F1 diagnostics across probe ground sampling distance, building footprint area, and omission adjacency (three-seed means).}
\label{tab:feature-and-stratified}
\centering
\footnotesize\microtypesetup{protrusion=false}
\setlength{\tabcolsep}{4.2pt}
\renewcommand{\arraystretch}{1.12}
\begin{tabular*}{\textwidth}{@{\extracolsep{\fill}}L{166pt}C{75pt}C{75pt}C{79pt}C{81pt}@{}}
\toprule
\multicolumn{5}{@{}l}{\textbf{A. DINOv2 Spatial Pooling Scope Ablation (Macro-F1, Mean $\pm$ SD)}} \\
\midrule
\textbf{Pooled Spatial Representation} & \textbf{U.S.\ In-Domain Test} & \textbf{Eight-Country Probe} & \textbf{U.S.\ Gain vs.\ Interior} & \textbf{Probe Gain vs.\ Interior} \\
\midrule
Unlocalized scene average only ($\mathbf{z}^{\mathrm{glb}}$) & \msd{0.3286}{0.0022} & \msd{0.2398}{0.0079} & $-0.0987$ (control) & $-0.1689$ (control) \\
Target footprint interior only ($\mathbf{z}^{\mathrm{tgt}}$) & \msd{0.4273}{0.0230} & \msd{0.4087}{0.0175} & Reference & Reference \\
Target interior + scene context & \msd{0.4394}{0.0202} & \msd{0.4204}{0.0176} & $+0.0121$ & $+0.0117$ \\
Target interior + 12-m neighborhood ring + scene & \msd{\textbf{0.4809}}{\textbf{0.0114}} & \msd{0.4414}{0.0098} & $\mathbf{+0.0536}$ & $+0.0327$ \\
Full four-block probe (adding $\mathbf{z}^{\mathrm{tgt}}-\mathbf{z}^{\mathrm{ring}}$) & \msd{0.4627}{0.0145} & \msd{\textbf{0.4432}}{\textbf{0.0197}} & $+0.0354$ & $\mathbf{+0.0345}$ \\
\midrule
\multicolumn{5}{@{}l}{\textbf{B. Stratified Macro-F1 Across Sensor Resolution, Footprint Area, and Omission Adjacency}} \\
\midrule
\textbf{Evaluation Stratum (Sample Count)} & \textbf{G4: SatlasPretrain} & \textbf{G4: SAM 3} & \textbf{G2: DINOv3-SAT} & \textbf{G3: DINOv3-Web} \\
\midrule
Probe GSD: 0.10~m UAV mosaics ($n=756$) & 0.2356 & 0.3070 & 0.2649 & \textbf{0.3321} \\
Probe GSD: 0.15~m UAV mosaics ($n=1,416$) & 0.2587 & 0.2965 & 0.2866 & \textbf{0.3539} \\
Probe GSD: 0.50~m national aerial ($n=5,724$) & 0.4063 & 0.3985 & 0.4392 & \textbf{0.4690} \\
Probe GSD: unlisted urban aerial ($n=1,997$) & 0.3860 & 0.4112 & 0.4177 & \textbf{0.4764} \\
\addlinespace[2pt]
Probe building area $<50\,\text{m}^2$ ($n=2,734$) & 0.3892 & 0.3900 & 0.4250 & \textbf{0.4413} \\
Probe building area $50\text{--}150\,\text{m}^2$ ($n=1,872$) & 0.4030 & 0.4047 & 0.4320 & \textbf{0.4808} \\
Probe building area $150\text{--}500\,\text{m}^2$ ($n=1,700$) & 0.3974 & 0.4271 & 0.4575 & \textbf{0.4899} \\
Probe building area $>500\,\text{m}^2$ ($n=902$) & 0.3905 & 0.4219 & 0.4724 & \textbf{0.5083} \\
\addlinespace[2pt]
Omissions adjacent to mapped roofs (U.S.\ / Probe) & \spair{\textbf{0.533}}{\textbf{0.460}} & \spair{0.508}{0.424} & \spair{0.507}{0.433} & \spair{0.525}{0.447} \\
Standalone building omissions (U.S.\ / Probe) & \spair{\textbf{0.679}}{0.503} & \spair{0.667}{0.482} & \spair{0.630}{0.487} & \spair{0.661}{\textbf{0.538}} \\
\bottomrule
\end{tabular*}
\end{table*}

\textbf{Spatial stride and feature hierarchy outweigh parameter count.}
Coarse output token lattices erase fine geometric discrepancies regardless of
backbone size. Within G1, patch-8 Clay~v1.5~\cite{clay2024v15} achieves 0.4762
Macro-F1 on U.S.\ imagery, outperforming all four patch-16 masked encoders by
0.022 to 0.057. On small U.S.\ roofs below $50\,\text{m}^2$, Clay~v1.5 reaches
0.4648 in Table~\ref{tab:feature-and-stratified}B, surpassing stride-16
DINOv3-Web by 0.0303 and stride-32 SkySense-HR~\cite{guo2024skysense} by 0.0788,
while ranking first across all 13 models on existing U.S.\ buildings at 0.4474
in Table~\ref{tab:family-verdict-breakdown}A and nine-way U.S.\ building failure
attribution at 0.3727 in Table~\ref{tab:reason-uncertainty}. Within G2,
654-million-parameter SkySense-HR is more than twice the size of DINOv3-SAT and
over seven times larger than 88-million-parameter SatlasPretrain, yet pooling
its Stage-4 1/32 grid lowers U.S.\ Macro-F1 to 0.4431 and international
road-segment F1 to 0.2068. On rigid U.S.\ building offsets and cleared parcels,
Clay~v1.5 recalls 75.4\% and 36.2\% of cases, whereas SkySense-HR recalls only
32.6\% and 2.9\%. The physical reason is direct: at 1.25~m/pixel, a $16\times16$
patch covers $400\,\text{m}^2$ and a $32\times32$ patch covers
$1,600\,\text{m}^2$, mixing a $50\,\text{m}^2$ house into surrounding yards
before upsampling, whereas an $8\times8$ patch spans $100\,\text{m}^2$ and
keeps interior and 12-meter ring features distinct.

Multi-scale pyramid hierarchy and explicit vector supervision explain why
compact 88-million-parameter SatlasPretrain~\cite{bastani2023satlas} leads
overall U.S.\ verification at 0.4977, driven by strong performance on road
junctions at 0.6162 and candidate building omissions at 0.6284. Whereas plain
Vision Transformers~\cite{dosovitskiy2021vit} project pixels directly into 14-
or 16-pixel patches, Swin-B~\cite{liu2021swin} preserves 4-, 8-, and 16-pixel
feature stages trained directly against building polygons and road graphs.
Equal-pixel masked reconstruction in G1~\cite{he2022mae,cong2022satmae}, by
contrast, assigns thin two-to-four-pixel road centerlines negligible loss weight
relative to broad roofs and fields. A parallel localization effect appears
within G5: SigLIP~2~\cite{tschannen2025siglip2} exceeds global-contrast
RemoteCLIP~\cite{radford2021clip,liu2024remoteclip} by 0.0239 in-domain and by
0.0465 on 0.10~m drone mosaics because dense local self-distillation and region
captioning preserve spatial structure lost by a single image-level token.

\textbf{Pretraining resolution and modality priors govern cross-sensor drift.}
Even at identical 1/16 output stride, G1 encoders divide sharply by pretraining
resolution. DOFA~\cite{xiong2024dofa} at 0.4211 and
Copernicus-FM~\cite{wang2025copernicusfm} at 0.4193 tune their spectral
hypernetworks primarily to 10--60~m satellite archives and barely match the
image-blind mining-metadata MLP at 0.4197 on 1.25~m aerial tiles, whereas
sub-meter fMoW-trained Scale-MAE~\cite{reed2023scalemae} reaches 0.4475.
TerraMind~1.0~\cite{jakubik2025terramind} exposes modality mismatch even more
clearly: passing aerial RGB tiles through its 10~m Sentinel-2 tokenizer permits
linear heads to fit U.S.\ NAIP texture at 0.4541, yet zero-shot transfer to
0.10--0.50~m international imagery collapses existing-building F1 to 0.1985 and
shrinks predicted building support to 2.2\%, against an empirical support rate
of 62.5\%.

High-resolution aerial and orbital encoders suffer a related decision-boundary
shift abroad. Across the eight-country probe, SatlasPretrain, Clay~v1.5, and
Scale-MAE cut their predicted building support rates from 42.4--51.8\%
in-domain down to 21.3--25.8\%, misclassifying 62.7--83.6\% of valid
international buildings and 56.8--63.3\% of tree-occluded roofs as map defects.
Open-world G3 and language-aligned G5 models hold predicted support steady at
51.5\% on DINOv3-Web, 50.4\% on SigLIP~2, and 46.0\% on RemoteCLIP. Stratified
results across sensor resolutions in Table~\ref{tab:feature-and-stratified}B
isolate two mechanisms behind this divergence:
\begin{enumerate}
\item \emph{Multi-scale open-world views versus fixed-altitude orbital tiles.}
DINOv3-Web and DINOv3-SAT~\cite{simeoni2025dinov3} share the exact
304-million-parameter ViT-L/16 backbone and self-distillation loss, with input
normalization altering Macro-F1 by at most 0.0043 in
Table~\ref{tab:main-benchmark}. The twins perform identically on 1.25~m U.S.\
aerial imagery at 0.4744 versus 0.4755, then separate progressively as ground
resolution sharpens past 0.6~m satellite training data: DINOv3-Web leads by
0.0298 at 0.50~m national aerial surveys, 0.0673 at 0.15~m UAV mosaics, and
0.0672 at 0.10~m UAV mosaics, where DINOv2~\cite{oquab2023dinov2} reaches
0.3495. Fixed-altitude orbital tiles depict individual houses as
10-to-30-pixel nadir patches; when 0.10~m drone orthophotos expand a single
corrugated roof across 100 to 250 pixels with visible facade perspective,
satellite-only features misread close-up roof sheets as bare ground, doubling
DINOv3-SAT's predicted defect rate to 47.8\% compared with 24.2\% on
DINOv3-Web. Web photography exposes DINOv3-Web to buildings across every
physical distance from street level to aerial views.
\item \emph{Metadata hypernetwork extrapolation and sub-meter patch shrinkage.}
Feeding $g_s = 0.10$~m into GSD-conditioned weight generators trained at or
above 0.5~m/pixel forces out-of-range extrapolation, dropping Clay~v1.5 to
0.2546 and TerraMind~1.0 to 0.2226 at 0.10~m while shrinking Clay's $8\times8$
patch to $0.8\times0.8$~m, narrower than a single corrugated roof sheet.
Explicit resolution tags therefore cannot substitute for multi-scale visual
pretraining.
\end{enumerate}

\subsection{Nonvisual Shortcuts and the Role of Neighborhood Context}
\label{subsec:conditioning-and-shortcuts}

\begin{table*}[t]
\caption{Per-queue verification Macro-F1 across all 13 foundation models and per-verdict F1 breakdown (U.S.\ in-domain test / eight-country probe) for the leading U.S.\ aerial (SatlasPretrain) and international transfer (DINOv3-Web) encoders.}
\label{tab:family-verdict-breakdown}
\centering
\footnotesize\microtypesetup{protrusion=false}
\setlength{\tabcolsep}{4.5pt}
\renewcommand{\arraystretch}{1.10}
\begin{tabular*}{\textwidth}{@{\extracolsep{\fill}}L{140pt}C{85pt}C{85pt}C{85pt}C{85pt}@{}}
\toprule
\multicolumn{5}{@{}l}{\textbf{A. Three-Seed Mean Macro-F1 by Verification Queue (U.S.\ In-Domain Test / Eight-Country Probe)}} \\
\midrule
\textbf{Paradigm / Foundation Model} & \textbf{Existing Buildings} & \textbf{Candidate Omissions} & \textbf{Road Segments} & \textbf{Road Junctions} \\
\midrule
G4: SatlasPretrain (Swin-B) & \fpair{0.4016}{0.3243} & \fpair{\textbf{0.6284}}{0.5404} & \fpair{0.3447}{0.3028} & \fpair{\textbf{0.6162}}{0.3535} \\
G4: SAM 3 (ViT-32L/14) & \fpair{0.4188}{0.3665} & \fpair{0.6007}{0.5128} & \fpair{0.3583}{0.3083} & \fpair{0.5345}{0.4071} \\
G3: DINOv3-Web (ViT-L/16) & \fpair{0.4103}{\textbf{0.4514}} & \fpair{0.6136}{\textbf{0.5530}} & \fpair{0.3763}{0.3747} & \fpair{0.4973}{\textbf{0.4761}} \\
G3: DINOv2 (ViT-L/14) & \fpair{0.3890}{0.4143} & \fpair{0.5793}{0.5365} & \fpair{0.3334}{\textbf{0.3922}} & \fpair{0.5493}{0.4297} \\
G2: DINOv3-SAT (ViT-L/16) & \fpair{0.3921}{0.3911} & \fpair{0.6039}{0.5212} & \fpair{0.3554}{0.3620} & \fpair{0.5506}{0.4022} \\
G2: SkySense-HR (Swin-v2-H) & \fpair{0.3604}{0.3734} & \fpair{0.5321}{0.4452} & \fpair{0.3082}{0.2068} & \fpair{0.5716}{0.3599} \\
G1: Clay v1.5 (ViT-L/8) & \fpair{\textbf{0.4474}}{0.2940} & \fpair{0.6095}{0.4743} & \fpair{0.3405}{0.3356} & \fpair{0.5076}{0.3321} \\
G1: TerraMind 1.0 (ViT-B/16) & \fpair{0.3819}{0.1985} & \fpair{0.5671}{0.4941} & \fpair{0.3561}{0.3263} & \fpair{0.5114}{0.3311} \\
G1: Scale-MAE (ViT-L/16) & \fpair{0.3855}{0.3172} & \fpair{0.5756}{0.4874} & \fpair{\textbf{0.3954}}{0.2774} & \fpair{0.4336}{0.3613} \\
G1: DOFA (ViT-L/16) & \fpair{0.3717}{0.3311} & \fpair{0.5164}{0.4616} & \fpair{0.3627}{0.2833} & \fpair{0.4338}{0.3693} \\
G1: Copernicus-FM (ViT-L/16) & \fpair{0.3614}{0.3589} & \fpair{0.5349}{0.4539} & \fpair{0.3750}{0.2887} & \fpair{0.4058}{0.3317} \\
G5: SigLIP 2 (ViT-L/16) & \fpair{0.3846}{0.4014} & \fpair{0.5704}{0.5304} & \fpair{0.3182}{0.3895} & \fpair{0.4944}{0.3879} \\
G5: RemoteCLIP (ViT-L/14) & \fpair{0.3658}{0.3540} & \fpair{0.5271}{0.5081} & \fpair{0.3253}{0.3332} & \fpair{0.4537}{0.4371} \\
\midrule
\multicolumn{5}{@{}l}{\textbf{B. Per-Verdict F1 Decomposition (SatlasPretrain on U.S.\ Test / DINOv3-Web on Eight-Country Probe)$^{\S}$}} \\
\midrule
\textbf{Verification Queue} & \textbf{Supported / Rejected} & \textbf{Misaligned} & \textbf{Contradicted / Missing} & \textbf{Unverifiable} \\
\midrule
Existing buildings & \fpair{0.7263}{0.7188} & \fpair{0.1861}{0.2256} & \fpair{0.1060}{0.3342} & \fpair{0.5880}{0.5271} \\
Candidate omissions & \fpair{0.7864}{0.8018} & -- (three-class queue) & \fpair{0.5385}{0.5982} & \fpair{0.5602}{0.2589} \\
Road segments & \fpair{0.8979}{0.8475} & \fpair{0.0000}{0.0000} & \fpair{0.0000}{0.2712} & \fpair{0.4809}{0.3803} \\
Road junctions & \fpair{0.7450}{0.5756} & \fpair{0.3851}{0.2429} & \fpair{0.7256}{0.6580} & \fpair{0.6092}{0.4278} \\
\bottomrule
\end{tabular*}\\[3pt]
{\raggedright\footnotesize $^{\S}$Test support counts ($n$, U.S.\ / probe) across the four verdict columns: existing buildings (2,132 / 3,709; 109 / 713; 36 / 279; 1,034 / 1,238), candidate omissions (706 / 1,694; --; 150 / 358; 230 / 417), road segments (404 / 929; 5 / 54; 3 / 51; 38 / 55), and road junctions (61 / 150; 16 / 54; 70 / 173; 17 / 19). Three-seed standard deviations remain $\le 0.056$ on existing buildings, $\le 0.039$ on omissions, $\le 0.036$ on road segments, and $\le 0.079$ on road junctions.\par}
\end{table*}

\textbf{Nonvisual metadata and tile-level priors inflate in-domain scores
before collapsing abroad.} The control rows at the bottom of
Table~\ref{tab:main-benchmark} highlight an essential lesson for data-centric
geospatial benchmark design~\cite{roscher2024datacentric}. An unlocalized
scene-average embedding $\mathbf{z}^{\mathrm{glb}}$ assigns every claim in a
tile the exact same vector, yet still reaches 0.3356 Macro-F1 on U.S.\ test
scenes by exploiting tile-wide blur and urban density cues. Image-blind
candidate-mining statistics go even further, reaching 0.4197 via MLP on U.S.\
claims and matching orbital encoders DOFA and Copernicus-FM without reading a
single pixel because proposal confidence correlates with U.S.\ sampling strata.
On the held-out eight-country probe, both shortcuts collapse: unlocalized scene
priors fall to 0.2183, indistinguishable from the 0.2114 class-frequency
baseline, while the mining-metadata MLP drops to 0.2820 alone and 0.2139 when
combined with polygon geometry, trailing every visual backbone by a wide margin.

\textbf{Surrounding 12-meter neighborhood context is essential for visual
verification.} Ablating spatial pooling blocks on DINOv2 in
Table~\ref{tab:feature-and-stratified}A demonstrates that inspecting pixels
strictly inside a queried polygon is insufficient. Footprint-interior pooling
alone achieves 0.4273 Macro-F1 on U.S.\ scenes and 0.4087 abroad. Appending
tile-wide scene context adds just 0.0121 in-domain, whereas incorporating the
12-meter exterior neighborhood ring alongside scene context elevates Macro-F1 by
0.0536 in-domain to 0.4809 and by 0.0327 abroad to 0.4414. Echoing contextual
receptive-field findings in aerial road and building
interpretation~\cite{mnih2010roads,batra2019connectivity}, that 12-meter buffer
captures cast wall shadows, adjacent roof eaves responsible for more than
three-quarters of rejected omission proposals, and connecting road branches.
Adding the explicit linear difference
$\mathbf{z}^{\mathrm{tgt}}-\mathbf{z}^{\mathrm{ring}}$ slightly reduces U.S.\
linear-probe F1 by 0.0182 while edging probe F1 to 0.4432, indicating that
figure--ground contrast across object borders is nonlinear. Combining target
and ring regions also makes localized probes virtually insensitive to input
normalization statistics: swapping DINOv3-SAT between native SAT-493M and
ImageNet normalization shifts Macro-F1 by at most 0.0043, compared with a
0.0296 degradation on unlocalized scene features.

\subsection{Physical Failure Attribution and Shared Single-Object Limits}
\label{subsec:physical-failures}

\begin{table*}[t]
\caption{Physical failure-mechanism attribution and uncertainty quality across all 13 frozen foundation models (three-seed means $\pm$ SD), comparing intrinsic verdict entropy $\tilde{H}$ against supervised linear certainty readout $u^{\mathrm{sup}}$.}
\label{tab:reason-uncertainty}
\centering
\footnotesize\microtypesetup{protrusion=false}
\setlength{\tabcolsep}{3.2pt}
\renewcommand{\arraystretch}{1.11}
\begin{tabular*}{\textwidth}{@{\extracolsep{\fill}}lccccccr@{}}
\toprule
& \multicolumn{2}{c}{\textbf{7-Way Mechanism F1}} & \textbf{9-Way Bldg F1} & \textbf{Cause Ground.} & \textbf{Error AUROC} & \multicolumn{2}{c}{\textbf{Human Ambiguity AUROC}} \\
\cmidrule(lr){2-3}\cmidrule(lr){4-4}\cmidrule(lr){5-5}\cmidrule(lr){6-6}\cmidrule(l){7-8}
\multirow{-2}{*}[-0.35ex]{\textbf{Paradigm / Model}} & \textbf{U.S.\ Test} & \textbf{8-Country} & \textbf{U.S.\ / Probe} & \textbf{U.S.\ / Probe (\%)} & \textbf{U.S.\ / Probe ($\tilde{H}$)} & \textbf{Low ($\tilde{H} \to u^{\mathrm{sup}}$)} & \textbf{High vs.\ Low} \\
\midrule
G4: SatlasPretrain & \msd{0.3907}{0.0092} & \msd{0.3803}{0.0201} & \fpair{0.3474}{0.2619} & \spair{\textbf{61.4}}{\textbf{59.6}} & \fpair{0.6738}{0.5835} & \apair{0.5886}{0.6737} & 0.6974 \\
G4: SAM 3 & \msd{0.3756}{0.0095} & \msd{0.3852}{0.0026} & \fpair{0.3366}{\textbf{0.2736}} & \spair{58.0}{55.4} & \fpair{\textbf{0.6821}}{0.6026} & \apair{0.5273}{\textbf{0.6827}} & \textbf{0.7030} \\
\quad G4 paradigm mean & \mval{0.3831} & \mval{\textbf{0.3828}} & \fpair{\textbf{0.3420}}{\textbf{0.2677}} & \spair{\textbf{59.7}}{\textbf{57.5}} & \fpair{\textbf{0.6780}}{0.5930} & \apair{0.5580}{\textbf{0.6782}} & \textbf{0.7002} \\
\midrule
G3: DINOv3-Web & \msd{0.4016}{0.0068} & \msd{\textbf{0.3905}}{\textbf{0.0104}} & \fpair{0.3415}{0.2461} & \spair{57.8}{59.3} & \fpair{0.6750}{\textbf{0.6739}} & \apair{0.5963}{0.6712} & 0.6952 \\
G3: DINOv2 & \msd{0.3772}{0.0070} & \msd{0.3470}{0.0167} & \fpair{0.3223}{0.2431} & \spair{59.9}{53.9} & \fpair{0.6491}{0.6358} & \apair{\textbf{0.5966}}{0.6571} & 0.6753 \\
\quad G3 paradigm mean & \mval{\textbf{0.3894}} & \mval{0.3688} & \fpair{0.3319}{0.2446} & \spair{58.9}{56.6} & \fpair{0.6621}{\textbf{0.6549}} & \apair{\textbf{0.5964}}{0.6641} & 0.6852 \\
\midrule
G2: DINOv3-SAT & \msd{\textbf{0.4041}}{\textbf{0.0067}} & \msd{0.3806}{0.0029} & \fpair{0.3357}{0.2680} & \spair{58.6}{56.8} & \fpair{0.6588}{0.6460} & \apair{0.5737}{0.6611} & 0.6791 \\
G2: SkySense-HR & \msd{0.3368}{0.0160} & \msd{0.2531}{0.0081} & \fpair{0.2712}{0.1825} & \spair{54.9}{40.2} & \fpair{0.6456}{0.5909} & \apair{0.5261}{0.5718} & 0.5847 \\
\quad G2 paradigm mean & \mval{0.3704} & \mval{0.3168} & \fpair{0.3035}{0.2253} & \spair{56.7}{48.5} & \fpair{0.6522}{0.6184} & \apair{0.5499}{0.6165} & 0.6319 \\
\midrule
G1: Clay v1.5 & \msd{0.3997}{0.0061} & \msd{0.2634}{0.0149} & \fpair{\textbf{0.3727}}{0.2307} & \spair{57.9}{41.9} & \fpair{0.6727}{0.5670} & \apair{0.5552}{0.6222} & 0.6397 \\
G1: TerraMind 1.0 & \msd{0.3470}{0.0190} & \msd{0.2172}{0.0055} & \fpair{0.3206}{0.2103} & \spair{58.4}{36.9} & \fpair{0.6000}{0.6263} & \apair{0.5751}{0.6327} & 0.6509 \\
G1: Scale-MAE & \msd{0.3531}{0.0026} & \msd{0.3447}{0.0120} & \fpair{0.3150}{0.2226} & \spair{56.6}{52.2} & \fpair{0.6610}{0.5613} & \apair{0.5341}{0.6077} & 0.6282 \\
G1: DOFA & \msd{0.3318}{0.0129} & \msd{0.2288}{0.0114} & \fpair{0.2774}{0.1848} & \spair{56.7}{37.3} & \fpair{0.6322}{0.5878} & \apair{0.5478}{0.5942} & 0.6101 \\
G1: Copernicus-FM & \msd{0.3368}{0.0009} & \msd{0.2424}{0.0218} & \fpair{0.2800}{0.2291} & \spair{54.4}{36.8} & \fpair{0.6287}{0.5916} & \apair{0.5423}{0.6089} & 0.6233 \\
\quad G1 paradigm mean & \mval{0.3537} & \mval{0.2593} & \fpair{0.3131}{0.2155} & \spair{56.8}{41.0} & \fpair{0.6389}{0.5868} & \apair{0.5509}{0.6131} & 0.6304 \\
\midrule
G5: SigLIP 2 & \msd{0.3512}{0.0092} & \msd{0.3468}{0.0086} & \fpair{0.3086}{0.2179} & \spair{59.3}{53.3} & \fpair{0.6639}{0.6480} & \apair{0.5818}{0.6598} & 0.6798 \\
G5: RemoteCLIP & \msd{0.3369}{0.0027} & \msd{0.2973}{0.0043} & \fpair{0.2793}{0.2180} & \spair{57.2}{44.9} & \fpair{0.6595}{0.6143} & \apair{0.5224}{0.6325} & 0.6507 \\
\quad G5 paradigm mean & \mval{0.3441} & \mval{0.3221} & \fpair{0.2940}{0.2180} & \spair{58.2}{49.1} & \fpair{0.6617}{0.6311} & \apair{0.5521}{0.6461} & 0.6652 \\
\bottomrule
\end{tabular*}
\end{table*}

Tables~\ref{tab:family-verdict-breakdown} and~\ref{tab:reason-uncertainty}
examine performance across individual claim queues and test whether frozen
representations distinguish the underlying physical mechanism of each map
discrepancy. Across queues, candidate omissions and road junctions reach 0.50
to 0.63 Macro-F1 in-domain, whereas existing buildings and road segments span
0.31 to 0.45 because rare defect classes weigh heavily on unweighted Macro-F1:
SatlasPretrain misses all eight U.S.\ road-segment defect instances, and
DINOv3-Web absorbs four-fifths of international road alignment anomalies into
the supported class in Table~\ref{tab:family-verdict-breakdown}B.

\textbf{Physical cause grounding separates resilient representations from
superficial correlations.} Seven-way physical mechanism probes in
Table~\ref{tab:reason-uncertainty} exceed the 0.1429 uniform-chance baseline
across all 13 backbones, reaching 0.4041 in-domain on DINOv3-SAT, 0.4016 on
DINOv3-Web, and 0.3997 on Clay~v1.5. Conditioning on claims where the primary
verdict head already flagged a non-supported outcome reveals a striking
cross-domain split. On U.S.\ test tiles, all five paradigms identify the
correct physical failure mechanism on 56.7--59.7\% of correctly flagged claims,
led by SatlasPretrain at 61.4\%. Under eight-country transfer, G4 dense
supervised models at 57.5\% and G3 open-world self-distilled models at 56.6\%
preserve physical cause grounding, whereas G1 masked EO models fall to a
41.0\% group mean, dropping below 37.5\% on Copernicus-FM, TerraMind~1.0, and
DOFA while sub-meter Scale-MAE retains 52.2\%. Nearly three out of five correct
non-supported foreign predictions made by orbital masked encoders thus assign
the right verdict for the wrong physical reason.

\begin{figure*}[t]
\centering
\includegraphics[width=0.96\textwidth]{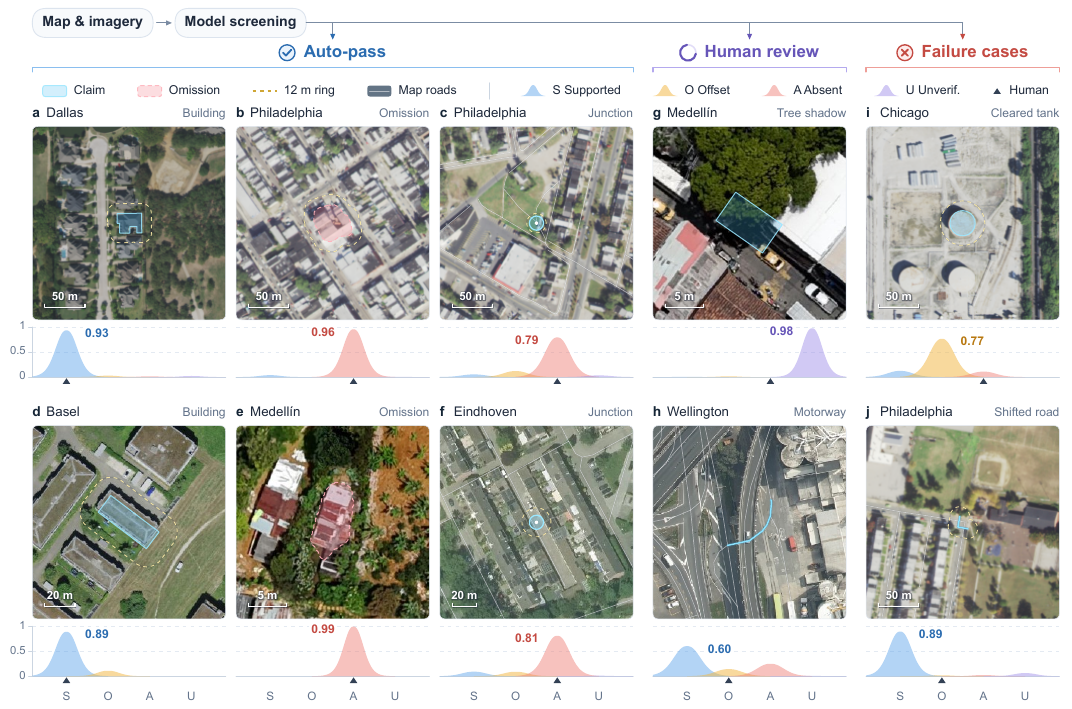}
\caption{Three-tier human--machine screening workflow illustrated on ten
representative U.S.\ and international claims. Paired map vectors and overhead
crops are routed by calibrated confidence and predictive entropy into automated
acceptance, human review, or residual high-confidence model failures, evaluated
with SatlasPretrain on U.S.\ aerial scenes and DINOv3-Web on international
aerial and drone scenes. Beneath each crop, upper half-violin curves display
calibrated posterior probabilities across supported, misaligned, absent, and
unverifiable outcomes, where peak height measures class probability on a linear
unit scale, curve width expands monotonically with normalized predictive
entropy, and black triangles mark the human reference verdict.}
\label{fig:qualitative}
\end{figure*}

Mechanism-level profiles tie each paradigm's failure modes directly to its
training objective:
\begin{itemize}
\item \textbf{Boundary supervision sharpens coordinate offsets while
under-filtering non-building clutter (G4).} Promptable billion-mask
segmentation~\cite{kirillov2023sam,carion2025sam3} primes SAM~3 to lock onto
closed geometric contours regardless of semantic category. On the international
probe, G4 leads nine-way building failure attribution at 0.2677 and
rigid-offset F1 at 0.418 on SAM~3 and 0.395 on SatlasPretrain, recalling 49.5\%
of rigid offsets and 45.7\% of outline mismatches on SAM~3, roughly 20
percentage points above DINOv3-Web. Without object-class semantics, however,
SAM~3 rejects only 30.4\% of standalone non-building clutter proposals compared
with 51.7--60.2\% on G3, pulling its overall probe support rate down to 23.0\%.
\item \textbf{Multi-scale self-distillation leads occlusion abstention and
clutter filtering while softening fine shape edits (G3).} Open-world
part-to-whole self-distillation~\cite{caron2021dino,simeoni2025dinov3} separates
foliage and courtyard clutter from built structures across viewing scales. On
the probe, DINOv3-Web leads overall seven-way mechanism F1 at 0.3905, canopy and
shadow attribution at 0.462, and non-building clutter filtering at 0.507.
Consequently, G3 models correctly abstain on 77.9--78.7\% of tree-occluded
claims, more than double the 27.3--38.8\% abstention rate of orbital EO leaders,
and reject 83.0--86.8\% of roof-edge spillovers. Their 14-to-16-pixel token
stride limits probe outline-mismatch recall to 26.8--36.8\% and routes roughly
two-fifths of cleared lots conservatively toward abstention.
\item \textbf{Language alignment dampens fine metric shifts, while local
distillation restores boundary sensitivity (G5).} Image captions describe
object presence rather than two-meter coordinate shifts, leaving G5 lowest on
international rigid-offset recall at 16.9--24.9\% and outline mismatch at
12.7--17.5\%. Within G5, however, SigLIP~2's local
self-distillation~\cite{tschannen2025siglip2} raises probe seven-way mechanism
F1 by 0.0495 over RemoteCLIP~\cite{liu2024remoteclip}, boosts roof-edge
spillover F1 from 0.355 to 0.555, and lifts conditional cause grounding by 8.4
percentage points.
\item \textbf{Scene-wide registration drift and polyline curvature remain
universal single-object blind spots.} Across 12 of the 13 models, abstention
recall on misregistered international omission candidates ($n = 98$) stays
between 1.0\% and 15.0\%, while 39.1--68.0\% are misclassified as confirmed
missing buildings, reaching 68.0\% on DINOv3-Web. Zero-shot mechanism
predictions over all 341 misregistered international claims explain why: while
SAM~3 assigns 40.4\% to rigid offset, single-object heads on RemoteCLIP,
SatlasPretrain, TerraMind~1.0, and Copernicus-FM classify 40.6--53.6\% of
datum-shifted claims as absent objects. Lacking multi-object polygonal or
vertex-graph coupling across neighboring footprints~\cite{girard2021framefield,zorzi2022polyworld},
inspecting a single polygon in isolation cannot distinguish a uniform four-meter
tile shift from an unmapped roof adjacent to a displaced footprint, and average
pooling along buffered road segments erases centerline curvature.
\end{itemize}

\begin{table*}[t]
\caption{Human-in-the-loop defect triage, selective verification at 50\% coverage, human--model certainty alignment, and scene-level trust estimation across leading foundation models (three-seed means).}
\label{tab:hitl-and-area}
\centering
\footnotesize\microtypesetup{protrusion=false}
\setlength{\tabcolsep}{3.3pt}
\renewcommand{\arraystretch}{1.13}
\begin{tabular*}{\textwidth}{@{\extracolsep{\fill}}lccccccccc@{}}
\toprule
& \multicolumn{3}{c}{\textbf{Defect Triage Prioritization}} & \multicolumn{2}{c}{\textbf{Selective Acc.\ (50\% Cov.)}} & \multicolumn{2}{c}{\textbf{Human Certainty F1}} & \multicolumn{2}{c}{\textbf{Scene Trust ($\ge 5$ Claims)}} \\
\cmidrule(lr){2-4}\cmidrule(lr){5-6}\cmidrule(lr){7-8}\cmidrule(l){9-10}
\multirow{-2}{*}[-0.35ex]{\textbf{Verifier}} & \textbf{AUPRC} & \textbf{Top-10\% Rec.\ (Lift)} & \textbf{Top-20\% Rec.} & \textbf{All Claims} & \textbf{Decidable} & \textbf{High} & \textbf{Low ($\Delta\tilde{H}$)} & \textbf{Sup.\ / Def.\ $\rho$} & \textbf{Hard MAE} \\
\midrule
\multicolumn{10}{@{}l}{\textbf{A. U.S.\ In-Domain Test ($n=5,011$; base defect rate $\pi_{\mathrm{def}} = 7.76\%$; 144 scenes)}} \\
\midrule
Extractor heuristic & 0.1062 & 16.7\% ($1.67\times$) & 38.3\% & -- & -- & -- & -- & -- & -- \\
G4: SatlasPretrain & 0.3589 & \textbf{47.1\%} ($\mathbf{4.71\times}$) & 62.6\% & 79.1\% & 88.7\% & 0.5015 & 0.2748 ($+0.085$) & \spair{0.850}{0.570} & 0.122 \\
G4: SAM 3 & 0.3398 & 44.7\% ($4.47\times$) & 62.5\% & 79.0\% & 89.8\% & 0.4968 & \textbf{0.2871} ($+0.077$) & \spair{0.854}{0.609} & 0.093 \\
G1: Clay v1.5 & 0.3327 & 44.6\% ($4.47\times$) & \textbf{63.8\%} & 78.2\% & 87.7\% & 0.4870 & 0.2810 ($+0.071$) & \spair{\textbf{0.873}}{0.604} & 0.125 \\
G3: DINOv3-Web & \textbf{0.3663} & 42.7\% ($4.27\times$) & 62.0\% & \textbf{79.5\%} & \textbf{91.4\%} & \textbf{0.5215} & 0.2367 ($+0.075$) & \spair{0.855}{\textbf{0.617}} & \textbf{0.073} \\
G2: DINOv3-SAT & 0.3309 & 42.6\% ($4.26\times$) & 58.0\% & 75.1\% & 86.3\% & 0.4969 & 0.2283 ($+0.073$) & \spair{0.867}{0.596} & 0.124 \\
\midrule
\multicolumn{10}{@{}l}{\textbf{B. Eight-Country Transfer Probe ($n=9,893$; base defect rate $\pi_{\mathrm{def}} = 17.00\%$; 945 scenes)}} \\
\midrule
Extractor heuristic & 0.1934 & 14.3\% ($1.43\times$) & 27.4\% & -- & -- & -- & -- & -- & -- \\
G2: DINOv3-SAT & \textbf{0.4381} & \textbf{29.3\%} ($\mathbf{2.93\times}$) & \textbf{47.7\%} & 64.1\% & 72.8\% & 0.4389 & 0.3259 ($+0.079$) & \spair{0.398}{0.469} & 0.273 \\
G3: DINOv3-Web & 0.4096 & 28.7\% ($2.87\times$) & 45.3\% & \textbf{74.5\%} & \textbf{84.0\%} & 0.4838 & \textbf{0.3270} ($+0.098$) & \spair{0.516}{\textbf{0.478}} & \textbf{0.151} \\
G5: SigLIP 2 & 0.4069 & 28.9\% ($2.89\times$) & 45.4\% & 69.0\% & 79.2\% & 0.4524 & 0.3060 ($+0.080$) & \spair{0.516}{0.426} & 0.205 \\
G3: DINOv2 & 0.4004 & 28.5\% ($2.85\times$) & 43.6\% & 66.3\% & 74.0\% & \textbf{0.4851} & 0.2632 ($+0.080$) & \spair{0.491}{0.395} & 0.227 \\
G4: SAM 3 & 0.3756 & 26.7\% ($2.67\times$) & 42.7\% & 55.1\% & 63.9\% & 0.4163 & 0.2485 ($+0.024$) & \spair{\textbf{0.534}}{0.401} & 0.272 \\
\bottomrule
\end{tabular*}
\end{table*}

Figure~\ref{fig:qualitative} shows how these complementary strengths and shared
failure modes play out across a three-tier human--machine screening workflow.
In the automated acceptance tier, calibrated verifiers match human auditors
with sharp, narrow half-violin posteriors on valid buildings in Dallas and
Basel at 0.93 and 0.89 confidence, unmapped roofs in Philadelphia and
Medell\'in at 0.96 and 0.99, and false junction proposals in Philadelphia and
Eindhoven at 0.79 and 0.81. In the human-review tier, deep tree shadow over an
unbuilt Medell\'in parcel triggers decisive abstention as unverifiable at 0.98
in panel~(g), whereas a displaced Wellington motorway ramp produces a wide,
high-entropy posterior ($\tilde{H} = 0.69$, split across 0.60 supported, 0.25
absent, and 0.14 misaligned) in panel~(h) that routes the road to manual
inspection. The failure tier illustrates high-confidence errors that evade
single-object thresholding: a demolished Chicago storage-tank pad mistaken for
a shifted building at 0.77 confidence in panel~(i) and a displaced Philadelphia
road centerline accepted at 0.89 in panel~(j).

\subsection{Uncertainty Calibration and Human-in-the-Loop Auditing}
\label{subsec:trustworthiness-hitl}

\textbf{Vision--language alignment stabilizes cross-domain calibration while
supervised and orbital encoders grow overconfident.} Single-parameter
temperature scaling~\cite{guo2017calibration} on U.S.\ validation logits lowers
13-model mean ECE from 0.0658 to 0.0542 in-domain, led by SAM~3 at 0.0450 and
Clay~v1.5 at 0.0488 in Table~\ref{tab:main-benchmark}. Under zero-shot transfer
to international imagery where defect prevalence doubles, post-hoc source-domain
calibration degrades under simultaneous sensor and prior
shift~\cite{ovadia2019shift,gawlikowski2023uncertainty}: dense supervised G4
and orbital G2 models become markedly overconfident, rising to group-mean ECEs
of 0.1355 and 0.1310 and reaching 0.1522 on SatlasPretrain and 0.1752 on
SkySense-HR. Tight supervised or fixed-altitude decision margins cause
unfamiliar roof textures to cross U.S.\ class boundaries with inflated logits.
Vision--language encoders in G5 anchor visual embeddings to sensor-invariant
text concepts, restraining logit excursion and maintaining the lowest
cross-domain calibration error at 0.0504 on RemoteCLIP and 0.0581 on SigLIP~2,
alongside 0.0621 on DINOv2 and the smallest accuracy drop across domains.

\textbf{Self-error detection and human visual hesitation require distinct
uncertainty readouts.} Comparing intrinsic verdict entropy $\tilde{H}$ against
the supervised linear certainty head $u^{\mathrm{sup}}$ in
Table~\ref{tab:reason-uncertainty} and Table~\ref{tab:hitl-and-area} uncovers
two complementary uncertainty regimes:
\begin{enumerate}
\item \emph{Intrinsic entropy flags cross-domain model errors on G3 and G5 but
degrades on supervised G4 and masked G1.} Whereas predictive entropy serves as a
standard baseline for misclassification detection in-domain~\cite{hendrycks2017msp},
its cross-domain reliability depends strongly on pretraining paradigm. On U.S.\
test scenes, G4 at 0.6780 AUROC and G3 at 0.6621 distinguish incorrect verdicts
from correct ones at similar fidelity. Across the international probe,
DINOv3-Web preserves self-error AUROC at 0.6739, rising to 0.6782 when combined
with $u^{\mathrm{sup}}$, followed by SigLIP~2 at 0.6480 and DINOv3-SAT at
0.6460. By contrast, G4 drops to 0.5930 and G1 drops to 0.5868, confirming that
supervised and metadata-conditioned heads remain confident even when wrong on
unfamiliar sensors.
\item \emph{Supervised encoders retain visual ambiguity signals internally but
require an explicit certainty probe to expose them.} Across high, medium, and
low human certainty tiers in Table~\ref{tab:hitl-and-area}, model accuracy
declines and predictive entropy rises monotonically: on DINOv3-Web, Macro-F1
steps down from 0.4838 to 0.3990 to 0.3270 while entropy increases by 0.098 and
correlates positively with human inspection time ($\rho = 0.189$). Raw verdict
entropy alone, however, predicts low-certainty human
hesitation~\cite{klie2024annotation} only modestly at 0.5224--0.5966 AUROC, and
reaches just 0.5273 on SAM~3. Fitting the linear certainty readout
$u^{\mathrm{sup}}$ to the same frozen embeddings raises human-ambiguity AUROC on
every model, lifting the 13-backbone mean from 0.5587 to 0.6366. SAM~3 records
the largest jump of 0.1554 to lead all encoders at 0.6827 overall and 0.7030
between high- and low-certainty claims, ahead of SatlasPretrain at 0.6974 and
DINOv3-Web at 0.6952. Dense supervised features therefore preserve blur, shadow,
and canopy cues even when task-trained verdict heads suppress them.
\end{enumerate}

Calibrated uncertainty turns frozen backbones into high-yield auditing
assistants. Because residual high-confidence failures make unsupervised map
overwriting unsafe, calibrated posteriors deliver their greatest operational
impact by steering human inspection in Table~\ref{tab:hitl-and-area}:
\begin{itemize}
\item \emph{Selective verification.} Referring the 50\% most uncertain claims
to human mappers under a coverage--risk protocol~\cite{geifman2017selective}
raises DINOv3-Web four-way accuracy from 66.6\% to 79.5\% in-domain (reaching
91.4\% on visually decidable claims) and from 61.9\% to 74.5\% zero-shot abroad
(84.0\% on decidable claims).
\item \emph{Defect-queue prioritization.} Ranking review queues by calibrated
defect probability $s_i^{\mathrm{def}}$ concentrates real discrepancies near the
top of the queue. Inspecting only the top 10\% of U.S.\ claims captures 47.1\%
of all actionable map defects under SatlasPretrain, corresponding to a
$\mathrm{Lift}(0.10)$ of $4.71\times$, and reaches 63.8\% defect recall at a
20\% review budget under Clay~v1.5 while tripling extractor-heuristic AUPRC
from 0.1062 to 0.3663 on DINOv3-Web. Zero-shot across eight countries,
DINOv3-SAT achieves the highest defect AUPRC at 0.4381 with a $2.93\times$ lift
at 10\% budget and 47.7\% recall at 20\% budget, closely trailed by DINOv3-Web
at 0.4096 and SigLIP~2 at 0.4069, more than doubling raw extractor ranking at
0.1934.
\item \emph{District-level trust estimation.} Rolling object probabilities up
to scene level via Eq.~\eqref{eq:area-trust} complements intrinsic regional
completeness indicators~\cite{barron2014,herfort2023completeness} with direct
visual verification, tracking empirical tile support with Spearman $\rho = 0.873$
in-domain on Clay~v1.5 and $\rho = 0.534$ abroad on SAM~3, while DINOv3-Web
leads scene defect-density ranking across both domains with $\rho = 0.617$ and
0.073 MAE in-domain and $\rho = 0.478$ and 0.151 MAE abroad.
\end{itemize}

\begin{table*}[t]
\caption{Synthesis of verification strengths, underlying architectural mechanisms, and task-driven selection guidelines across the five evaluated foundation-model paradigms.}
\label{tab:paradigm-guidelines}
\centering
\footnotesize\microtypesetup{protrusion=false}
\setlength{\tabcolsep}{3pt}
\renewcommand{\arraystretch}{1.12}
\begin{tabular*}{\textwidth}{@{\extracolsep{\fill}}M{0.155\textwidth}V{0.108\textwidth}V{0.108\textwidth}V{0.118\textwidth}M{0.248\textwidth}M{0.193\textwidth}@{}}
\toprule
\theadL{\textbf{Paradigm and}\\\textbf{Evaluated Models}} & \theadC{\textbf{U.S.\ Aerial}\\\textbf{Macro-F1}} & \theadC{\textbf{0.10~m UAV}\\\textbf{Macro-F1}} & \theadC{\textbf{Probe ECE /}\\\textbf{Error AUROC}} & \theadL{\textbf{Primary Architectural}\\\textbf{and Data Mechanism}} & \theadL{\textbf{Recommended}\\\textbf{Operational Role}} \\
\midrule
\textbf{G1: EO Masked}\newline Clay v1.5, TerraMind, Scale-MAE, DOFA, Copernicus-FM
& Moderate--High\par 0.419--0.476
& Low\par 0.223--0.294
& 0.071--0.139\par 0.587 AUROC
& Stride-8 aerial reconstruction in Clay leads small roofs (0.465) and U.S.\ building causes (0.373), whereas 10~m orbital priors, pixel-uniform MSE, and GSD extrapolation drop foreign cause grounding to 41.0\%.
& Matched-scale national aerial audits ($\ge 0.5$~m) using fine-stride ($\le 1/8$) aerial checkpoints. \\
\midrule
\textbf{G2: Orbital SSL}\newline DINOv3-SAT, SkySense-HR
& Moderate--High\par 0.443--0.476
& Low--Moderate\par 0.243--0.265
& 0.087--0.175\par 0.618 AUROC
& Sub-meter 1/16 self-distillation in DINOv3-SAT leads U.S.\ 7-way causes (0.404) and foreign triage AUPRC (0.438), but fixed orbital viewing scale loses 0.067 on drone tiles and 1/32 pooling blurs small roofs.
& High-recall defect triage across 0.5--1.25~m satellite and national aerial basemaps at $\le 1/16$ stride. \\
\midrule
\textbf{G3: Open-World SSL}\newline DINOv3-Web, DINOv2
& High\par 0.463--0.474
& \textbf{Highest}\par 0.332--\textbf{0.350}
& 0.062--0.088\par \textbf{0.655} AUROC
& Multi-distance web photography preserves cross-sensor support stability (51.5\%), cause grounding (56.6\%), canopy abstention (78\%), and error-aware entropy (0.674 on Web), though 1/14--1/16 patches soften minor shape edits.
& Default zero-shot multi-country map auditing, 0.10--0.15~m UAV rapid response, and selective abstention. \\
\midrule
\textbf{G4: Map \& Mask Sup.}\newline SatlasPretrain, SAM 3
& \textbf{Highest}\par 0.478--\textbf{0.498}
& Low--Moderate\par 0.236--0.307
& 0.119--0.152\par \textbf{0.678} Amb.$^{\star}$
& Multi-stage Swin vector supervision leads junctions (0.616) and billion-mask training leads foreign offsets (0.418 F1), but texture and clutter overconfidence flatten raw entropy until paired with a certainty head (0.683).
& In-domain aerial quality assurance ($4.71\times$ lift) and offset screening paired with an explicit certainty head. \\
\midrule
\textbf{G5: Vision--Language}\newline SigLIP 2, RemoteCLIP
& Moderate\par 0.418--0.442
& Moderate--High\par 0.279--0.325
& \textbf{0.050}--0.058\par 0.631 AUROC
& Language alignment anchors sensor-invariant logits (lowest foreign ECE and $-0.012$ transfer drop) while smoothing two-meter offsets; local distillation in SigLIP~2 adds 0.047 UAV F1 and 8.4\% cause grounding.
& Fixed-threshold cross-region geospatial agents and calibration ensembling with G3 or G4 backbones. \\
\bottomrule
\end{tabular*}\\[3pt]
{\raggedright\footnotesize $^{\star}$For G4, 0.678 denotes group-mean supervised human-ambiguity AUROC via $u^{\mathrm{sup}}$ (raw intrinsic self-error AUROC is 0.593).\par}
\end{table*}

Synthesizing Sections~\ref{subsec:paradigm-reversal} through~\ref{subsec:trustworthiness-hitl},
four architectural factors govern open-map verification: output stride and
multi-stage hierarchy control small-roof and junction acuity; pretraining scale
diversity governs cross-sensor transfer; supervision objective trades sharp
metric offset sensitivity in G4 against clutter rejection and error-aware
entropy in G3 and cross-domain logit stability in G5; and isolated single-object
pooling leaves all five paradigms blind to scene-wide datum shifts.

\section{Perspectives, Selection Guidelines, and Pathways Forward}
\label{sec:perspectives}

\subsection{Task-Driven Model Selection Guidelines}
\label{subsec:selection-guide}

Because each foundation-model paradigm excels along a distinct subset of
geometric acuity, sensor transfer, and uncertainty calibration, as synthesized
in Fig.~\ref{fig:quantitative-summary} and Table~\ref{tab:paradigm-guidelines},
practitioners should match backbone architecture to operational deployment
conditions:
\begin{itemize}
\item \textbf{Matched-resolution national aerial mapping (0.5--1.5~m/pixel).}
When target imagery matches pretraining sensor scale and regional morphology,
dense map supervision in SatlasPretrain and SAM~3 together with patch-8 aerial
reconstruction in Clay~v1.5 deliver peak sensitivity to small buildings, rigid
offsets, and road junctions alongside $4.71\times$ top-decile defect
discovery. Pairing G4 encoders with a lightweight linear certainty head
recovers strong visual ambiguity detection.
\item \textbf{Cross-country auditing and sub-decimeter drone response.} Across
diverse international orthophotos and 0.10--0.15~m UAV mosaics, fixed-scale
orbital encoders and U.S.-supervised models over-predict map defects.
Open-world multi-scale self-distilled models, led by DINOv3-Web and DINOv2,
provide the most reliable zero-shot backbone, preserving balanced support
rates, physical cause grounding, tree-canopy abstention, and intrinsic
self-error detection, while DINOv3-SAT remains well suited to high-recall
defect ranking on 0.50~m aerial basemaps.
\item \textbf{Fixed-threshold agent workflows and complementary ensembles.}
Grounded geospatial assistants and tool-using
agents~\cite{kuckreja2024geochat,yuan2026chatearthbench} that apply fixed
probability thresholds across countries benefit from the cross-domain logit
stability of vision--language models, particularly locally distilled SigLIP~2.
Where compute budgets permit, combining a fine-stride or boundary-supervised
encoder for geometric offset detection with an open-world or language-aligned
encoder for clutter filtering and calibrated abstention reconciles
single-family trade-offs.
\end{itemize}

\subsection{Breaking the Noisy-Map Pretraining Loop}
\label{subsec:datacentric-loop}

Our 50,000-claim audit exposes a quiet data-quality feedback loop inside
contemporary EO foundation-model
pretraining~\cite{vargasmunoz2021osm,northcutt2021confident,roscher2024datacentric}.
Large-scale supervised and multimodal pipelines routinely rasterize millions of
raw open-map footprints and road ways, drawn chiefly from OSM and derivative
catalogs, as unweighted training targets under assumed uniform fidelity. Yet empirical auditing shows
that 21.1\% of real map claims cannot be verified visually from a single image,
77.3\% of residual building proposals reflect roof-edge spillover around
existing footprints, and actionable defect rates more than double outside U.S.\
aerial basemaps from 7.76\% to 17.00\%. Training foundation encoders on
unfiltered community vectors bakes occluded corridors, demolished structures,
and regional completeness gaps directly into representation weights,
compounding cross-country overconfidence. Calibrated verifiers trained on
OpenMapTrust offer a practical upstream filter: weighting candidate training
masks by predicted visual support probability while masking unverifiable
instances from gradient updates.

\subsection{Architectural Priorities for Next-Generation Geospatial Models}
\label{subsec:future-blueprint}

The diagnostic evidence in Section~\ref{sec:results} points to four concrete
design priorities for future geospatial foundation models:
\begin{enumerate}
\item \textbf{True multi-altitude visual pretraining from 0.05~m to 10~m.}
DINOv3-Web's substantial lead over its identical ViT-L/16 satellite twin
DINOv3-SAT on drone imagery, together with the sub-decimeter breakdown of GSD
hypernetworks, demonstrates that scalar resolution embeddings cannot replace
visual exposure across physical viewing distances. Future EO encoders should
train jointly across sub-decimeter UAV orthophotos, national aerial surveys,
and orbital constellations under continuous multi-scale cropping.
\item \textbf{Fine spatial pyramids unified with self-distillation and language
alignment.} Coarse 1/16 and 1/32 patch grids blur small buildings and coordinate
offsets, class-agnostic contour supervision under-filters non-building clutter,
and pure global caption alignment smooths fine metric displacements. Coupling
hierarchical backbones at 1/8 or finer output stride with dense local
self-distillation and vision--language alignment provides a principled route to
combining geometric precision, clutter immunity, and stable calibration in one
encoder.
\item \textbf{Scene-level joint raster--vector reasoning with registration
estimation.} Inspecting polygons one at a time confuses uniform tile-wide datum
shift with missing buildings at up to a 68\% false-missing rate, while average
pooling along polylines discards road curvature. Extending polygonal frame-field
and vertex-graph representations~\cite{girard2021framefield,zorzi2022polyworld}
from de novo extraction to map verification, next-generation verifiers should
encode entire scenes of vector vertices, building footprints, and road graphs
jointly with image tokens via cross-attention, estimating a smooth local
registration field $\Delta(\mathbf{x})$ before judging individual object
validity.
\item \textbf{First-class abstention, physical cause heads, and prior-shift
recalibration.} Because roughly one-fifth of operational claims are visually
ambiguous, base defect rates vary more than twofold across regions, and
task-supervised heads suppress visual uncertainty unless paired with a
dedicated certainty readout, selective abstention~\cite{geifman2017selective},
shift-aware probability recalibration~\cite{ovadia2019shift}, and structured
annotation quality management~\cite{klie2024annotation} should become standard
components alongside source-domain temperature scaling.
\end{enumerate}

Three scope boundaries frame how OpenMapTrust-v1 should be interpreted and
extended. First, candidate omissions and model-proposed junctions originate from
OpenEarthMap and SAM-Road, meaning micro-structures invisible to both proposal
networks fall outside the queue; combining diverse proposal generators with
exhaustively annotated urban blocks will extend evaluation to unconditional
completeness. Second, natural defect rarity leaves modest U.S.\ test sample
sizes for linear road anomalies compared with the international probe,
motivating targeted multi-annotator campaigns over road edits. Third,
single-date orthophotos intentionally evaluate visible physical agreement
alone; coupling object verifiers with multi-temporal satellite stacks or digital
surface models will further separate recent construction from stale map records.

Integrating calibrated claim verifiers into live open-map changeset monitors
and collaborative curation platforms such as MapRoulette, JOSM, and Overture
quality pipelines can transform open-map maintenance into a continuous
human--machine partnership. Surfacing
co-registered imagery, calibrated defect risk, physical cause hypotheses, and
high-entropy abstention flags directly inside community editing queues focuses
human mappers on the 10--20\% of elements where genuine discrepancies
concentrate, bringing geospatial foundation models closer to knowing when to
trust, question, or defer on the maps they depend upon.

\section*{Data and Code Availability}

The frozen-backbone spatial probing SDK, feature-extraction and probe-training
scripts, scene-disjoint split manifest, and 15-model benchmark scorecards are
released under the MIT License at
\url{https://github.com/hityzsun/OpenMapTrust}. The complete OpenMapTrust-v1
dataset (49,786 usable claims across 2,576 scenes, packaged both as
crop-embedded Parquet shards and lossless full-scene archives alongside all 214
documented ingest exclusions) is hosted at
\url{https://huggingface.co/datasets/hityzsun/OpenMapTrust-v1}, with an
identical mirror linked from the code repository for regions with restricted
hub access. Human audit verdicts and physical failure-cause tags are released
under CC~BY~4.0, while OpenStreetMap claim geometries retain contributor
attribution under the Open Database License (ODbL~1.0)~\cite{osmCopyright}.
Overhead imagery preserves the upstream public and open licenses documented in
Table~\ref{tab:probe-sources}---public-domain USDA NAIP orthophotos for the
U.S.\ core and CC~BY~4.0, CC~BY-SA~4.0, Licence Ouverte~2.0, PDOK Open Data,
and swisstopo OGD archives for the eight-country probe---with the 72
CC~BY-SA~4.0 Freetown UAV scenes (705 claims) isolated in a separate archive so
users requiring strictly non-ShareAlike imagery can directly use the remaining
98.6\% corpus (49,081 claims across 2,504 scenes).

\FloatBarrier
\IEEEtriggeratref{79}
\bibliographystyle{IEEEtran}
\bibliography{IEEEabrv,references}

\begin{thebibliography}{10}
\providecommand{\url}[1]{#1}
\csname url@samestyle\endcsname
\providecommand{\newblock}{\relax}
\providecommand{\bibinfo}[2]{#2}
\providecommand{\BIBentrySTDinterwordspacing}{\spaceskip=0pt\relax}
\providecommand{\BIBentryALTinterwordstretchfactor}{4}
\providecommand{\BIBentryALTinterwordspacing}{\spaceskip=\fontdimen2\font plus
\BIBentryALTinterwordstretchfactor\fontdimen3\font minus
  \fontdimen4\font\relax}
\providecommand{\BIBforeignlanguage}[2]{{%
\expandafter\ifx\csname l@#1\endcsname\relax
\typeout{** WARNING: IEEEtran.bst: No hyphenation pattern has been}%
\typeout{** loaded for the language `#1'. Using the pattern for}%
\typeout{** the default language instead.}%
\else
\language=\csname l@#1\endcsname
\fi
#2}}
\providecommand{\BIBdecl}{\relax}
\BIBdecl
\renewcommand{\BIBentryALTinterwordstretchfactor}{4}

\bibitem{zhu2017dlrs}
X.~X. Zhu \emph{et~al.}, ``Deep learning in remote sensing: A comprehensive
  review and list of resources,'' \emph{{IEEE} Geosci. Remote Sens. Mag.},
  vol.~5, no.~4, pp. 8--36, Dec. 2017, doi: 10.1109/MGRS.2017.2762307.

\bibitem{persello2022sdg}
C.~Persello \emph{et~al.}, ``Deep learning and {Earth} observation to support
  the sustainable development goals: Current approaches, open challenges, and
  future opportunities,'' \emph{{IEEE} Geosci. Remote Sens. Mag.}, vol.~10,
  no.~2, pp. 172--200, Jun. 2022, doi: 10.1109/MGRS.2021.3136100.

\bibitem{tuia2024ai4eo}
D.~Tuia \emph{et~al.}, ``Artificial intelligence to advance {Earth}
  observation: A review of models, recent trends, and pathways forward,''
  \emph{{IEEE} Geosci. Remote Sens. Mag.}, vol.~13, no.~4, pp. 119--141, Dec.
  2025, doi: 10.1109/MGRS.2024.3425961.

\bibitem{goodchild2007vgi}
M.~F. Goodchild, ``Citizens as sensors: The world of volunteered geography,''
  \emph{GeoJournal}, vol.~69, no.~4, pp. 211--221, Nov. 2007, doi:
  10.1007/s10708-007-9111-y.

\bibitem{osmElements}
\BIBentryALTinterwordspacing
{OpenStreetMap Wiki}, ``Elements,'' accessed: Jul. 22, 2026. [Online].
  Available: \url{https://wiki.openstreetmap.org/wiki/Elements}
\BIBentrySTDinterwordspacing

\bibitem{haklay2010}
M.~Haklay, ``How good is volunteered geographical information? {A} comparative
  study of {OpenStreetMap} and {Ordnance Survey} datasets,'' \emph{Environ.
  Plan. B, Plan. Des.}, vol.~37, no.~4, pp. 682--703, Aug. 2010, doi:
  10.1068/b35097.

\bibitem{vargasmunoz2021osm}
J.~E. Vargas-Mu{\~n}oz, S.~Srivastava, D.~Tuia, and A.~X. Falc{\~a}o,
  ``{OpenStreetMap}: Challenges and opportunities in machine learning and
  remote sensing,'' \emph{{IEEE} Geosci. Remote Sens. Mag.}, vol.~9, no.~1, pp.
  184--199, Mar. 2021, doi: 10.1109/MGRS.2020.2994107.

\bibitem{girres2010}
J.-F. Girres and G.~Touya, ``Quality assessment of the {French} {OpenStreetMap}
  dataset,'' \emph{Trans. GIS}, vol.~14, no.~4, pp. 435--459, Aug. 2010, doi:
  10.1111/j.1467-9671.2010.01203.x.

\bibitem{neis2012street}
P.~Neis, D.~Zielstra, and A.~Zipf, ``The street network evolution of
  crowdsourced maps: {OpenStreetMap} in {Germany} 2007--2011,'' \emph{Future
  Internet}, vol.~4, no.~1, pp. 1--21, 2012, doi: 10.3390/fi4010001.

\bibitem{barron2014}
C.~Barron, P.~Neis, and A.~Zipf, ``A comprehensive framework for intrinsic
  {OpenStreetMap} quality analysis,'' \emph{Trans. GIS}, vol.~18, no.~6, pp.
  877--895, Dec. 2014, doi: 10.1111/tgis.12073.

\bibitem{anderson2019corporate}
J.~Anderson, D.~Sarkar, and L.~Palen, ``Corporate editors in the evolving
  landscape of {OpenStreetMap},'' \emph{ISPRS Int. J. Geo-Inf.}, vol.~8, no.~5,
  May 2019, {Art. no.} 232, doi: 10.3390/ijgi8050232.

\bibitem{barringtonleigh2017roads}
C.~Barrington-Leigh and A.~Millard-Ball, ``The world's user-generated road map
  is more than 80\% complete,'' \emph{PLOS ONE}, vol.~12, no.~8, Aug. 2017,
  {Art. no.} e0180698, doi: 10.1371/journal.pone.0180698.

\bibitem{herfort2023completeness}
B.~Herfort, S.~Lautenbach, J.~Porto~de Albuquerque, J.~Anderson, and A.~Zipf,
  ``A spatio-temporal analysis investigating completeness and inequalities of
  global urban building data in {OpenStreetMap},'' \emph{Nature Commun.},
  vol.~14, no.~1, Jul. 2023, {Art. no.} 3985, doi: 10.1038/s41467-023-39698-6.

\bibitem{biljecki2023quality}
F.~Biljecki, Y.~S. Chow, and K.~Lee, ``Quality of crowdsourced geospatial
  building information: A global assessment of {OpenStreetMap} attributes,''
  \emph{Build. Environ.}, vol. 237, Jun. 2023, {Art. no.} 110295, doi:
  10.1016/j.buildenv.2023.110295.

\bibitem{mnih2010roads}
V.~Mnih and G.~E. Hinton, ``Learning to detect roads in high-resolution aerial
  images,'' in \emph{Proc. Eur. Conf. Comput. Vis. (ECCV)}, 2010, pp. 210--223,
  doi: 10.1007/978-3-642-15567-3\_16.

\bibitem{sirko2021openbuildings}
W.~Sirko \emph{et~al.}, ``Continental-scale building detection from high
  resolution satellite imagery,'' arXiv:2107.12283, 2021.

\bibitem{bastani2023satlas}
F.~Bastani, P.~Wolters, R.~Gupta, J.~Ferdinando, and A.~Kembhavi,
  ``{SatlasPretrain}: A large-scale dataset for remote sensing image
  understanding,'' in \emph{Proc. IEEE/CVF Int. Conf. Comput. Vis. (ICCV)},
  Oct. 2023, pp. 16\,726--16\,736, doi: 10.1109/ICCV51070.2023.01538.

\bibitem{jakubik2023prithvi}
J.~Jakubik \emph{et~al.}, ``Foundation models for generalist geospatial
  artificial intelligence,'' arXiv:2310.18660, 2023.

\bibitem{roscher2024datacentric}
R.~Roscher \emph{et~al.}, ``Better, not just more: Data-centric machine
  learning for {Earth} observation,'' \emph{{IEEE} Geosci. Remote Sens. Mag.},
  vol.~12, no.~4, pp. 335--355, Dec. 2024, doi: 10.1109/MGRS.2024.3470986.

\bibitem{ghamisi2025responsible}
P.~Ghamisi \emph{et~al.}, ``Responsible artificial intelligence for {Earth}
  observation: Achievable and realistic paths to serve the collective good,''
  \emph{{IEEE} Geosci. Remote Sens. Mag.}, vol.~13, no.~3, pp. 72--96, Sep.
  2025, doi: 10.1109/MGRS.2025.3529726.

\bibitem{maggiori2017inria}
E.~Maggiori, Y.~Tarabalka, G.~Charpiat, and P.~Alliez, ``Can semantic labeling
  methods generalize to any city? {The} {Inria} aerial image labeling
  benchmark,'' in \emph{Proc. IEEE Int. Geosci. Remote Sens. Symp. (IGARSS)},
  Jul. 2017, pp. 3226--3229, doi: 10.1109/IGARSS.2017.8127684.

\bibitem{vanetten2018spacenet}
A.~Van~Etten, D.~Lindenbaum, and T.~M. Bacastow, ``{SpaceNet}: A remote sensing
  dataset and challenge series,'' arXiv:1807.01232, 2018.

\bibitem{xia2023openearthmap}
J.~Xia, N.~Yokoya, B.~Adriano, and C.~Broni-Bediako, ``{OpenEarthMap}: A
  benchmark dataset for global high-resolution land cover mapping,'' in
  \emph{Proc. IEEE/CVF Winter Conf. Appl. Comput. Vis. (WACV)}, Jan. 2023, pp.
  6243--6253, doi: 10.1109/WACV56688.2023.00619.

\bibitem{lacoste2023geobench}
A.~Lacoste \emph{et~al.}, ``{GEO-Bench}: Toward foundation models for {Earth}
  monitoring,'' in \emph{Adv. Neural Inf. Process. Syst. (NeurIPS)}, vol.~36,
  2023, pp. 51\,080--51\,093.

\bibitem{xiong2024earthnets}
Z.~Xiong, F.~Zhang, Y.~Wang, Y.~Shi, and X.~X. Zhu, ``{EarthNets}: Empowering
  artificial intelligence for {Earth} observation,'' \emph{{IEEE} Geosci.
  Remote Sens. Mag.}, vol.~13, no.~4, pp. 45--78, Dec. 2025, doi:
  10.1109/MGRS.2024.3466998.

\bibitem{marsocci2024pangaea}
V.~Marsocci \emph{et~al.}, ``{PANGAEA}: Assessing geospatial foundation models
  capabilities through a global and inclusive benchmark,'' \emph{{IEEE} Geosci.
  Remote Sens. Mag.}, vol.~14, no.~1, pp. 245--285, Mar. 2026, doi:
  10.1109/MGRS.2025.3628194.

\bibitem{fan2014munich}
H.~Fan, A.~Zipf, Q.~Fu, and P.~Neis, ``Quality assessment for building
  footprints data on {OpenStreetMap},'' \emph{Int. J. Geogr. Inf. Sci.},
  vol.~28, no.~4, pp. 700--719, Apr. 2014, doi: 10.1080/13658816.2013.867495.

\bibitem{daudt2018fcsiam}
R.~Caye~Daudt, B.~Le~Saux, and A.~Boulch, ``Fully convolutional {Siamese}
  networks for change detection,'' in \emph{Proc. IEEE Int. Conf. Image
  Process. (ICIP)}, Oct. 2018, pp. 4063--4067, doi: 10.1109/ICIP.2018.8451652.

\bibitem{zheng2021changestar}
Z.~Zheng, A.~Ma, L.~Zhang, and Y.~Zhong, ``Change is everywhere:
  Single-temporal supervised object change detection in remote sensing
  imagery,'' in \emph{Proc. IEEE/CVF Int. Conf. Comput. Vis. (ICCV)}, Oct.
  2021, pp. 15\,173--15\,182, doi: 10.1109/ICCV48922.2021.01491.

\bibitem{bastani2018roadtracer}
F.~Bastani \emph{et~al.}, ``{RoadTracer}: Automatic extraction of road networks
  from aerial images,'' in \emph{Proc. IEEE/CVF Conf. Comput. Vis. Pattern
  Recognit. (CVPR)}, Jun. 2018, pp. 4720--4728, doi: 10.1109/CVPR.2018.00496.

\bibitem{he2020sat2graph}
S.~He \emph{et~al.}, ``{Sat2Graph}: Road graph extraction through graph-tensor
  encoding,'' in \emph{Proc. Eur. Conf. Comput. Vis. (ECCV)}, 2020, pp. 51--67,
  doi: 10.1007/978-3-030-58586-0\_4.

\bibitem{hetang2024samroad}
C.~Hetang, H.~Xue, C.~Le, T.~Yue, W.~Wang, and Y.~He, ``{Segment Anything
  Model} for road network graph extraction,'' in \emph{Proc. IEEE/CVF Conf.
  Comput. Vis. Pattern Recognit. Workshops (CVPRW)}, Jun. 2024, pp. 2556--2566,
  doi: 10.1109/CVPRW63382.2024.00262.

\bibitem{sumbul2021bigearthnetmm}
G.~Sumbul \emph{et~al.}, ``{BigEarthNet-MM}: A large-scale, multimodal,
  multilabel benchmark archive for remote sensing image classification and
  retrieval {[Software and Data Sets]},'' \emph{{IEEE} Geosci. Remote Sens.
  Mag.}, vol.~9, no.~3, pp. 174--180, Sep. 2021, doi:
  10.1109/MGRS.2021.3089174.

\bibitem{li2025reobench}
X.~Li \emph{et~al.}, ``{REOBench}: Benchmarking robustness of {Earth}
  observation foundation models,'' in \emph{Adv. Neural Inf. Process. Syst.
  (NeurIPS)}, vol.~38, 2025, pp. 68\,313--68\,334.

\bibitem{yuan2026chatearthbench}
Z.~Yuan, Z.~Xiong, T.~Dujardin, X.~Li, L.~Mou, and X.~X. Zhu,
  ``{ChatEarthBench}: Benchmarking multimodal large language models for {Earth}
  observation,'' \emph{{IEEE} Geosci. Remote Sens. Mag.}, vol.~14, no.~2, pp.
  64--84, Jun. 2026, doi: 10.1109/MGRS.2026.3650840.

\bibitem{girard2021framefield}
N.~Girard, D.~Smirnov, J.~Solomon, and Y.~Tarabalka, ``Polygonal building
  extraction by frame field learning,'' in \emph{Proc. IEEE/CVF Conf. Comput.
  Vis. Pattern Recognit. (CVPR)}, Jun. 2021, pp. 5887--5896, doi:
  10.1109/CVPR46437.2021.00583.

\bibitem{zorzi2022polyworld}
S.~Zorzi, S.~Bazrafkan, S.~Habenschuss, and F.~Fraundorfer, ``{PolyWorld}:
  Polygonal building extraction with graph neural networks in satellite
  images,'' in \emph{Proc. IEEE/CVF Conf. Comput. Vis. Pattern Recognit.
  (CVPR)}, Jun. 2022, pp. 1938--1947, doi: 10.1109/CVPR52688.2022.00189.

\bibitem{northcutt2021confident}
C.~Northcutt, L.~Jiang, and I.~Chuang, ``Confident learning: Estimating
  uncertainty in dataset labels,'' \emph{J. Artif. Intell. Res.}, vol.~70, pp.
  1373--1411, Apr. 2021, doi: 10.1613/jair.1.12125.

\bibitem{vanetten2021sn7}
A.~Van~Etten, D.~Hogan, J.~M. Manso, J.~Shermeyer, N.~Weir, and R.~Lewis, ``The
  multi-temporal urban development {SpaceNet} dataset,'' in \emph{Proc.
  IEEE/CVF Conf. Comput. Vis. Pattern Recognit. (CVPR)}, Jun. 2021, pp.
  6394--6403, doi: 10.1109/CVPR46437.2021.00633.

\bibitem{chen2022bit}
H.~Chen, Z.~Qi, and Z.~Shi, ``Remote sensing image change detection with
  transformers,'' \emph{{IEEE} Trans. Geosci. Remote Sens.}, vol.~60, pp.
  1--14, 2022, doi: 10.1109/TGRS.2021.3095166.

\bibitem{mattyus2017deeproadmapper}
G.~M{\'a}ttyus, W.~Luo, and R.~Urtasun, ``{DeepRoadMapper}: Extracting road
  topology from aerial images,'' in \emph{Proc. IEEE Int. Conf. Comput. Vis.
  (ICCV)}, Oct. 2017, pp. 3458--3466, doi: 10.1109/ICCV.2017.372.

\bibitem{batra2019connectivity}
A.~Batra, S.~Singh, G.~Pang, S.~Basu, C.~Jawahar, and M.~Paluri, ``Improved
  road connectivity by joint learning of orientation and segmentation,'' in
  \emph{Proc. IEEE/CVF Conf. Comput. Vis. Pattern Recognit. (CVPR)}, Jun. 2019,
  pp. 10\,377--10\,385, doi: 10.1109/CVPR.2019.01063.

\bibitem{kuckreja2024geochat}
K.~Kuckreja, M.~S. Danish, M.~Naseer, A.~Das, S.~Khan, and F.~S. Khan,
  ``{GeoChat}: Grounded large vision-language model for remote sensing,'' in
  \emph{Proc. IEEE/CVF Conf. Comput. Vis. Pattern Recognit. (CVPR)}, Jun. 2024,
  pp. 27\,831--27\,840, doi: 10.1109/CVPR52733.2024.02629.

\bibitem{dosovitskiy2021vit}
A.~Dosovitskiy \emph{et~al.}, ``An image is worth 16x16 words: Transformers for
  image recognition at scale,'' in \emph{Proc. Int. Conf. Learn. Represent.
  (ICLR)}, 2021.

\bibitem{liu2021swin}
Z.~Liu \emph{et~al.}, ``{Swin} transformer: Hierarchical vision transformer
  using shifted windows,'' in \emph{Proc. IEEE/CVF Int. Conf. Comput. Vis.
  (ICCV)}, Oct. 2021, pp. 9992--10\,002, doi: 10.1109/ICCV48922.2021.00986.

\bibitem{wang2022sslreview}
Y.~Wang, C.~M. Albrecht, N.~A.~A. Braham, L.~Mou, and X.~X. Zhu,
  ``Self-supervised learning in remote sensing: A review,'' \emph{{IEEE}
  Geosci. Remote Sens. Mag.}, vol.~10, no.~4, pp. 213--247, Dec. 2022, doi:
  10.1109/MGRS.2022.3198244.

\bibitem{xiao2025rsfmsurvey}
A.~Xiao \emph{et~al.}, ``Foundation models for remote sensing and {Earth}
  observation: A survey,'' \emph{{IEEE} Geosci. Remote Sens. Mag.}, vol.~13,
  no.~4, pp. 297--324, Dec. 2025, doi: 10.1109/MGRS.2025.3576766.

\bibitem{he2022mae}
K.~He, X.~Chen, S.~Xie, Y.~Li, P.~Doll{\'a}r, and R.~Girshick, ``Masked
  autoencoders are scalable vision learners,'' in \emph{Proc. IEEE/CVF Conf.
  Comput. Vis. Pattern Recognit. (CVPR)}, Jun. 2022, pp. 15\,979--15\,988, doi:
  10.1109/CVPR52688.2022.01553.

\bibitem{cong2022satmae}
Y.~Cong \emph{et~al.}, ``{SatMAE}: Pre-training transformers for temporal and
  multi-spectral satellite imagery,'' in \emph{Adv. Neural Inf. Process. Syst.
  (NeurIPS)}, vol.~35, 2022, pp. 197--211.

\bibitem{sun2023ringmo}
X.~Sun \emph{et~al.}, ``{RingMo}: A remote sensing foundation model with masked
  image modeling,'' \emph{{IEEE} Trans. Geosci. Remote Sens.}, vol.~61, pp.
  1--22, 2023, doi: 10.1109/TGRS.2022.3194732.

\bibitem{noman2024satmaepp}
M.~Noman, M.~Naseer, H.~Cholakkal, R.~M. Anwar, S.~Khan, and F.~S. Khan,
  ``Rethinking transformers pre-training for multi-spectral satellite
  imagery,'' in \emph{Proc. IEEE/CVF Conf. Comput. Vis. Pattern Recognit.
  (CVPR)}, Jun. 2024, pp. 27\,811--27\,819, doi: 10.1109/CVPR52733.2024.02627.

\bibitem{hong2024spectralgpt}
D.~Hong \emph{et~al.}, ``{SpectralGPT}: Spectral remote sensing foundation
  model,'' \emph{{IEEE} Trans. Pattern Anal. Mach. Intell.}, vol.~46, no.~8,
  pp. 5227--5244, Aug. 2024, doi: 10.1109/TPAMI.2024.3362475.

\bibitem{szwarcman2024prithvi2}
D.~Szwarcman \emph{et~al.}, ``{Prithvi-EO-2.0}: A versatile multi-temporal
  foundation model for {Earth} observation applications,'' arXiv:2412.02732,
  2024.

\bibitem{fuller2023croma}
A.~Fuller, K.~Millard, and J.~R. Green, ``{CROMA}: Remote sensing
  representations with contrastive radar-optical masked autoencoders,'' in
  \emph{Adv. Neural Inf. Process. Syst. (NeurIPS)}, vol.~36, 2023.

\bibitem{clay2024v15}
\BIBentryALTinterwordspacing
{Clay Foundation}, ``{Clay} foundation model: An open source {AI} model for
  {Earth} (version 1.5),'' 2024, doi: 10.57967/hf/1537. [Online]. Available:
  \url{https://github.com/Clay-foundation/model}
\BIBentrySTDinterwordspacing

\bibitem{reed2023scalemae}
C.~J. Reed \emph{et~al.}, ``{Scale-MAE}: A scale-aware masked autoencoder for
  multiscale geospatial representation learning,'' in \emph{Proc. IEEE/CVF Int.
  Conf. Comput. Vis. (ICCV)}, Oct. 2023, pp. 4065--4076, doi:
  10.1109/ICCV51070.2023.00378.

\bibitem{xiong2024dofa}
Z.~Xiong \emph{et~al.}, ``Neural plasticity-inspired multimodal foundation
  model for {Earth} observation,'' arXiv:2403.15356, 2024.

\bibitem{wang2025copernicusfm}
Y.~Wang \emph{et~al.}, ``Towards a unified {Copernicus} foundation model for
  {Earth} vision,'' in \emph{Proc. IEEE/CVF Int. Conf. Comput. Vis. (ICCV)},
  Oct. 2025, pp. 9888--9899, doi: 10.1109/ICCV51701.2025.00922.

\bibitem{jakubik2025terramind}
J.~Jakubik \emph{et~al.}, ``{TerraMind}: Large-scale generative multimodality
  for {Earth} observation,'' in \emph{Proc. IEEE/CVF Int. Conf. Comput. Vis.
  (ICCV)}, Oct. 2025, pp. 7383--7394, doi: 10.1109/ICCV51701.2025.00693.

\bibitem{manas2021seco}
O.~Ma{\~n}as, A.~Lacoste, X.~Gir{\'o}-i Nieto, D.~V{\'a}zquez, and
  P.~Rodr{\'\i}guez, ``Seasonal contrast: Unsupervised pre-training from
  uncurated remote sensing data,'' in \emph{Proc. IEEE/CVF Int. Conf. Comput.
  Vis. (ICCV)}, Oct. 2021, pp. 9394--9403, doi: 10.1109/ICCV48922.2021.00928.

\bibitem{wang2023rsp}
D.~Wang, J.~Zhang, B.~Du, G.-S. Xia, and D.~Tao, ``An empirical study of remote
  sensing pretraining,'' \emph{{IEEE} Trans. Geosci. Remote Sens.}, vol.~61,
  pp. 1--20, 2023, doi: 10.1109/TGRS.2022.3176603.

\bibitem{guo2024skysense}
X.~Guo \emph{et~al.}, ``{SkySense}: A multi-modal remote sensing foundation
  model towards universal interpretation for {Earth} observation imagery,'' in
  \emph{Proc. IEEE/CVF Conf. Comput. Vis. Pattern Recognit. (CVPR)}, Jun. 2024,
  pp. 27\,662--27\,673, doi: 10.1109/CVPR52733.2024.02613.

\bibitem{wu2025skysensepp}
K.~Wu \emph{et~al.}, ``A semantic-enhanced multi-modal remote sensing
  foundation model for {Earth} observation,'' \emph{Nature Mach. Intell.},
  vol.~7, no.~8, pp. 1235--1249, Aug. 2025, doi: 10.1038/s42256-025-01078-8.

\bibitem{simeoni2025dinov3}
O.~Sim{\'e}oni \emph{et~al.}, ``{DINOv3},'' arXiv:2508.10104, 2025.

\bibitem{caron2021dino}
M.~Caron \emph{et~al.}, ``Emerging properties in self-supervised vision
  transformers,'' in \emph{Proc. IEEE/CVF Int. Conf. Comput. Vis. (ICCV)}, Oct.
  2021, pp. 9630--9640, doi: 10.1109/ICCV48922.2021.00951.

\bibitem{oquab2023dinov2}
M.~Oquab \emph{et~al.}, ``{DINOv2}: Learning robust visual features without
  supervision,'' \emph{Trans. Mach. Learn. Res.}, 2024.

\bibitem{kirillov2023sam}
A.~Kirillov \emph{et~al.}, ``Segment anything,'' in \emph{Proc. IEEE/CVF Int.
  Conf. Comput. Vis. (ICCV)}, Oct. 2023, pp. 3992--4003, doi:
  10.1109/ICCV51070.2023.00371.

\bibitem{ravi2024sam2}
N.~Ravi \emph{et~al.}, ``{SAM 2}: Segment anything in images and videos,''
  arXiv:2408.00714, 2024.

\bibitem{carion2025sam3}
N.~Carion \emph{et~al.}, ``{SAM 3}: Segment anything with concepts,''
  arXiv:2511.16719, 2025.

\bibitem{radford2021clip}
A.~Radford \emph{et~al.}, ``Learning transferable visual models from natural
  language supervision,'' in \emph{Proc. 38th Int. Conf. Mach. Learn. (ICML)},
  vol. 139, 2021, pp. 8748--8763.

\bibitem{zhai2023siglip}
X.~Zhai, B.~Mustafa, A.~Kolesnikov, and L.~Beyer, ``Sigmoid loss for language
  image pre-training,'' in \emph{Proc. IEEE/CVF Int. Conf. Comput. Vis.
  (ICCV)}, Oct. 2023, pp. 11\,941--11\,952, doi: 10.1109/ICCV51070.2023.01100.

\bibitem{liu2024remoteclip}
F.~Liu \emph{et~al.}, ``{RemoteCLIP}: A vision language foundation model for
  remote sensing,'' \emph{{IEEE} Trans. Geosci. Remote Sens.}, vol.~62, pp.
  1--16, 2024, {Art. no.} 4404416, doi: 10.1109/TGRS.2024.3390838.

\bibitem{zhang2024georsclip}
Z.~Zhang, T.~Zhao, Y.~Guo, and J.~Yin, ``{RS5M} and {GeoRSCLIP}: A large-scale
  vision-language dataset and a large vision-language model for remote
  sensing,'' \emph{{IEEE} Trans. Geosci. Remote Sens.}, vol.~62, pp. 1--23,
  2024, doi: 10.1109/TGRS.2024.3449154.

\bibitem{tschannen2025siglip2}
M.~Tschannen \emph{et~al.}, ``{SigLIP 2}: Multilingual vision-language encoders
  with improved semantic understanding, localization, and dense features,''
  arXiv:2502.14786, 2025.

\bibitem{klie2024annotation}
J.-C. Klie, R.~Eckart~de Castilho, and I.~Gurevych, ``Analyzing dataset
  annotation quality management in the wild,'' \emph{Comput. Linguist.},
  vol.~50, no.~3, pp. 817--866, Sep. 2024, doi: 10.1162/coli\_a\_00516.

\bibitem{usdaNAIP}
\BIBentryALTinterwordspacing
{U.S. Department of Agriculture Farm Service Agency}, ``{National Agriculture
  Imagery Program} information sheet,'' 2012. [Online]. Available:
  \url{https://www.fsa.usda.gov/Internet/FSA_File/naip_2012_final.pdf}
\BIBentrySTDinterwordspacing

\bibitem{oam}
\BIBentryALTinterwordspacing
{OpenAerialMap}, ``About {OpenAerialMap},'' accessed: Jul. 22, 2026. [Online].
  Available: \url{https://openaerialmap.org/about/}
\BIBentrySTDinterwordspacing

\bibitem{geifman2017selective}
Y.~Geifman and R.~El-Yaniv, ``Selective classification for deep neural
  networks,'' in \emph{Adv. Neural Inf. Process. Syst. (NeurIPS)}, vol.~30,
  2017.

\bibitem{he2016resnet}
K.~He, X.~Zhang, S.~Ren, and J.~Sun, ``Deep residual learning for image
  recognition,'' in \emph{Proc. IEEE Conf. Comput. Vis. Pattern Recognit.
  (CVPR)}, Jun. 2016, pp. 770--778, doi: 10.1109/CVPR.2016.90.

\bibitem{guo2017calibration}
C.~Guo, G.~Pleiss, Y.~Sun, and K.~Q. Weinberger, ``On calibration of modern
  neural networks,'' in \emph{Proc. 34th Int. Conf. Mach. Learn. (ICML)},
  vol.~70, 2017, pp. 1321--1330.

\bibitem{hendrycks2017msp}
D.~Hendrycks and K.~Gimpel, ``A baseline for detecting misclassified and
  out-of-distribution examples in neural networks,'' in \emph{Proc. Int. Conf.
  Learn. Represent. (ICLR)}, 2017.

\bibitem{gawlikowski2023uncertainty}
J.~Gawlikowski \emph{et~al.}, ``A survey of uncertainty in deep neural
  networks,'' \emph{Artif. Intell. Rev.}, vol.~56, no. Suppl. 1, pp.
  1513--1589, Oct. 2023, doi: 10.1007/s10462-023-10562-9.

\bibitem{ovadia2019shift}
Y.~Ovadia \emph{et~al.}, ``Can you trust your model's uncertainty? {Evaluating}
  predictive uncertainty under dataset shift,'' in \emph{Adv. Neural Inf.
  Process. Syst. (NeurIPS)}, vol.~32, 2019.

\bibitem{osmCopyright}
\BIBentryALTinterwordspacing
{OpenStreetMap Foundation}, ``Copyright and license,'' accessed: Aug. 26, 2026.
  [Online]. Available: \url{https://www.openstreetmap.org/copyright}
\BIBentrySTDinterwordspacing

\end{thebibliography}

\end{document}